\documentclass[11pt]{article}

\usepackage[preprint]{acl}

\usepackage{times}
\usepackage{latexsym}

\usepackage[T1]{fontenc}

\usepackage[utf8]{inputenc}

\usepackage{microtype}

\usepackage{inconsolata}

\usepackage{graphicx}

\usepackage{booktabs}
\usepackage{amsmath}
\usepackage{amssymb}
\usepackage{array}
\usepackage{longtable}
\usepackage{listings}
\usepackage{dblfloatfix}
\usepackage{multirow}

\newcolumntype{P}[1]{>{\raggedright\arraybackslash}p{#1}}
\newcolumntype{R}[1]{>{\raggedleft\arraybackslash}p{#1}}

\newcommand{\iv}[1]{{\scriptsize\color{black!55}#1}}
\newcommand{\hdr}[1]{\begin{tabular}[c]{@{}c@{}}#1\end{tabular}}
\newcommand{\hdrl}[1]{\begin{tabular}[c]{@{}l@{}}#1\end{tabular}}
\newcommand{\stackiv}[2]{\begin{tabular}[c]{@{}c@{}}#1\\[-2pt]\iv{#2}\end{tabular}}

\newcolumntype{d}{r@{}l}
\newcolumntype{I}{r@{}l@{\,\iv{[}}>{\scriptsize\color{black!55}}r@{}>{\scriptsize\color{black!55}}l@{\iv{,\,}}>{\scriptsize\color{black!55}}r@{}>{\scriptsize\color{black!55}}l<{]}}
\newcolumntype{B}{>{[}r@{}l@{,\,}r@{}l<{]}}

\title{Understanding Hidden-State Structure for Latent Communication in Multi-Agent LLMs}

\author{Weibo Li \quad Xiyang Hu \\
  Arizona State University \\
  \texttt{weiboli@asu.edu} \quad \texttt{xiyanghu@asu.edu}}

\begin{document}
\maketitle


\begin{abstract}
Latent communication methods for multi-agent LLMs often split hidden states into shared and private components, yet how agents' internal representations differ, how shared context reshapes them, and whether private-labeled features capture agent-specific information remain unclear. We study three same-model agents on GSM8K and MATH. After answering independently, each agent answers again after reading its own prior answer (own history), one shared answer, or all three answers. We compare their final-layer, last-token states by within-question dispersion and by the share of variance outside a shared linear subspace. First, relative to own history, reading all three answers brings states substantially closer and sharply reduces variance outside the shared subspace, largely because agents share more linear directions (with a smaller drop remaining when subspace dimension is held fixed). Second, alignment requires neither longer contexts nor changing answers: one shared answer of similar length aligns states even more strongly, and states still move closer when all final answers already agree. Third, sparse-dictionary features labeled private do not consistently follow these shifts, vary with initialization and threshold, and affect all three agents nearly equally; on synthetic data, even dictionaries that accurately recover ground-truth factors mislabel most of them under an absolute threshold yet label all of them correctly under a relative rule. A private label alone therefore does not show that a feature carries agent-specific information.
\end{abstract}


\section{Introduction}\label{sec:introduction}

\begin{figure}[t]
\centering
\includegraphics[width=\columnwidth]{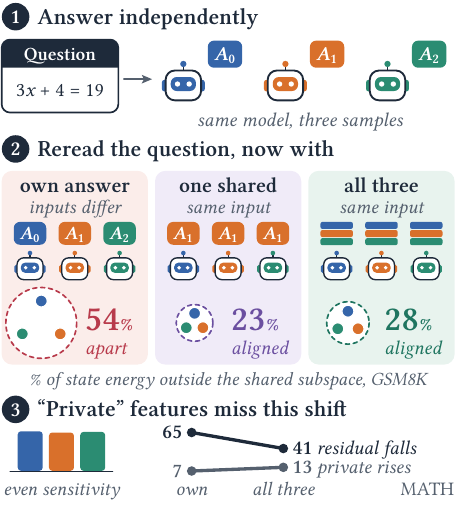}
\caption{Overview. (1)~Three same-model agents answer a math question independently. (2)~Each answers again after reading its own answer, one shared answer, or all three answers. Dots illustrate final-token states; percentages report the measured share of variation outside the shared subspace on GSM8K. (3)~Features labeled private by decoder-Jacobian support neither concentrate on one agent (bars, schematic) nor consistently follow the alignment in~(2) (lines: residual and private-labeled share on MATH, in \%).}
\label{fig:overview}
\end{figure}

\begin{figure*}[t]
\centering
\includegraphics[width=\textwidth]{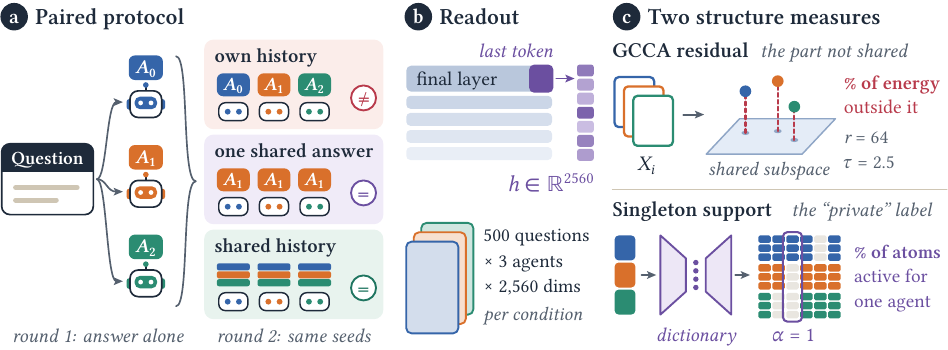}
\caption{Methodology. (a)~Paired protocol: after answering independently, each agent answers again after reading its own answer (own history), one shared answer, or all three answers (shared history), with the same second-round seed each time. (b)~Readout: the final-layer state at the last generated token, giving one 500~$\times$~3~$\times$~2,560 state tensor per condition and independent generation run (replicate). (c)~Measures: the GCCA residual (state energy outside the shared subspace) and singleton support (dictionary features, or atoms, whose decoder Jacobian exceeds threshold $\varepsilon$ in exactly one agent's block; \S\ref{sec:structure-measures}).}
\label{fig:method}
\end{figure*}

As multi-agent LLM systems move from text exchange toward direct hidden-state communication \citep{zheng2025thoughtcomm,zou2025latentmas,tang2025sde,du2026interlat}, several approaches split internal states into shared and private latent features. ThoughtComm, for example, labels each feature by the agents whose states it affects through the decoder (its decoder-Jacobian support) and uses the label to decide what to transmit \citep{zheng2025thoughtcomm}. These methods report benchmark gains, but little is known about the hidden states themselves: a feature that the decoder links to one agent need not encode information unique to that agent. Prior work evaluates the split through task accuracy, which leaves open how much representation structure real LLM agents share, how much is specific to one trajectory, and how the text they read changes this. We ask two questions: how do agents' internal states differ and change when they share text, and do decoder-defined private features reflect those differences?

We study these questions with \emph{homogeneous agents} sharing the same model, prompts, and settings. Without roles or private observations, initial differences come only from independent sampling, isolating shared context. Prior multi-agent debate work focuses on final-answer convergence \citep{qiao2026epistemic} and aggregation \citep{huang2024selfcorrect,choi2025debate}, yet agreement on answers can mask distinct internal states and need not imply persistent agent identities.

We evaluate three same-model agents on GSM8K \citep{cobbe2021gsm8k} and MATH \citep{hendrycks2021math} (Figure~\ref{fig:overview}). After answering each question independently, every agent answers again in second-round conditions that start from the same first-round answers and use the same second-round seed: reading only its own prior answer (\emph{own history}), all three prior answers (\emph{shared history}), or the same single prior answer (\emph{one shared answer}; Figure~\ref{fig:method}). From the final-layer hidden states at the last generated token, we compute three quantities (\S\ref{sec:setup}). The \emph{GCCA residual} is the share of centered state variance (energy) outside a subspace shared by all three agents, found by generalized canonical correlation analysis (lower values mean stronger linear alignment). \emph{Within-question dispersion} is the spread of the three agents' states on the same question. \emph{Singleton support} is the share of features in a Jacobian-sparse dictionary whose decoder sensitivity exceeds a threshold for exactly one agent; it follows the criterion ThoughtComm uses to label private features.

Our first finding is that reading shared answers makes the agents' states more alike. In the first round, 38.3\% of centered state variance on GSM8K and 58.8\% on MATH lies outside the shared subspace, versus a 9.0\% and 6.8\% PCA-truncation floor when all three agents' states are replaced by identical copies of one agent (Appendix~\ref{app:copied-view-control}). Relative to own history, shared history cuts the GCCA residual by 26.3 and 23.8 percentage points (pp) on GSM8K and MATH, and by 25.7 and 22.9 pp on held-out questions. Most of this reduction reflects the agents sharing more linear directions (about 47 vs.\ 27 on GSM8K and 35 vs.\ 18 on MATH); holding the number of shared directions fixed yields drops of 6.6 and 5.8 pp (\S\ref{sec:shared-history}). Direct within-question dispersion (normalized to the first-round variance scale) drops by 58\% and 65\% from the first round, and still falls relative to own history on questions where every agent gives the same final answer across all four conditions, showing that answer agreement alone does not account for the alignment (\S\ref{sec:unanimous-answers}). Moreover, one shared answer suffices to align states, lowering the residual by 31.4 and 34.6 pp relative to own history at matched prompt format and average input length, so alignment does not require a longer context (\S\ref{sec:one-shared-answer}).

Our second finding is that decoder-defined private features do not consistently follow these changes. If singleton support tracked agent-specific variation, reading shared history instead of own history should reduce it. On MATH, however, singleton support rises in all nine combinations of three runs and three dictionary seeds; on GSM8K, own-history support is already at most 0.20\% at the primary threshold, leaving no room to drop (\S\ref{sec:private-features}). The count of private-labeled features also varies sharply with dictionary initialization and threshold, while individual singleton features affect all three agents nearly equally. The labeling rule itself is equally decisive: on synthetic data, two dictionaries that accurately recover all 12 planted factors label only 3 correctly under an absolute threshold yet all 12 under a relative rule (\S\ref{sec:interpreting-private-labels}). A private label alone therefore does not show that a feature carries information unique to one agent.

In summary, we bring paired own-history controls from output-level debate studies \citep{hao2026flips,kong2026collapse,bertalanic2026consensus,choi2025debate} to hidden-state analysis, show that shared text (even a single shared answer) aligns same-model representations even when final answers already agree, and demonstrate that decoder-defined private labels depend heavily on initialization, sensitivity spread, and the labeling rule.


\section{Related Work}\label{sec:related-work}

\paragraph{Latent communication.}
Recent methods let LLM agents exchange internal representations alongside or in place of text. ThoughtComm partitions the last-token hidden state into shared and private features via decoder-Jacobian support to decide what to transmit \citep{zheng2025thoughtcomm}. Other work exchanges KV caches \citep{zou2025latentmas}, hidden-state deltas \citep{tang2025sde}, or last-layer states \citep{du2026interlat}, while a causal audit tests whether received latents can be replaced by the receiver's own message \citep{zhang2026latentchannels}. These works design or audit ways to transmit latents; we examine the hidden states and private-feature labels they rely on.

\paragraph{Homogeneous agents.}
Agents sharing a model, prompts, and generation settings still produce distinct trajectories via independent sampling. Prior work formalizes permutation symmetry in multi-agent discussions \citep{wang2023symmetry,wang2024rethinking}, models exchangeable debate agents \citep{feng2026pear}, attributes differences to sampling \citep{estornell2024multillm,qiao2026epistemic,yang2026scaling} or a shared prior with sampling \citep{choi2025debate}, compares diversity against budget-matched self-consistency \citep{ferreira2026symmetric}, and measures speaker-free conformity \citep{hu2026conformity}. We look inside the model instead: how the states of sampled trajectories differ, and how they respond to shared text.

\paragraph{Dispersion and collapse.}
Single-model studies quantify output variation \citep{lin2024generating}, semantic uncertainty \citep{kuhn2023semantic,farquhar2024semantic}, and hidden-state uncertainty across generations \citep{chen2024inside,kossen2024sep}. In multi-agent debate, shared histories reduce output diversity \citep{nguyen2026creativemad,kong2026collapse,xu2025adaptive}, yet agreeing answers can hide divergent reasoning \citep{wang2026consistency}. At the activation level, \citet{rose2026collusion} compare middle-layer cosine similarity under collusion prompts. We measure final-layer states under controlled histories, including when final answers already agree.

\paragraph{Own-history controls.}
Output- and belief-level studies isolate peer influence by contrasting debate with self-reflection \citep{hao2026flips}, self-conditioning \citep{kong2026collapse}, isolated topologies \citep{choi2025debate}, and self-correction baselines \citep{bertalanic2026consensus,du2023debate}, while \citet{ni2026silent} show agents can retain their original premise internally while yielding to a majority. We apply this control to hidden states and match first-round answers and seeds across branches, which separates the effect of shared context from that of answering a second time.

\paragraph{Multi-view dictionaries.}
Multi-view dictionaries and crosscoders separate shared from exclusive features, but assignments depend on the objective and decision rule \citep{lindsey2024crosscoders,minder2025sparsity,jiralerspong2026crossarch}. Exclusive features can arise even when views match \citep{mishrasharma2025insights}, though a null test with identical models does not observe this artifact \citep{kassem2026delta}. Absolute Jacobian thresholds confound scale with sparsity \citep{farnik2025jacobian}, learned features vary across seeds \citep{paulo2025seeds,gerasimov2026unstable}, and decoder sensitivity need not reflect input dependence \citep{demou2026fmxcoders}. We therefore test whether such labels track agent-specific structure.


\section{Setup and Measures}\label{sec:setup}

\subsection{Agents, histories, and readout}\label{sec:agents-histories-readout}

Three agents share one Qwen3-4B model \citep{qwen2025qwen3} with thinking disabled. They receive identical system and first-round prompts and sample independently at temperature 0.7, with no role or identity assigned. On both GSM8K and MATH, we use 500 questions for dictionary fitting and 500 disjoint questions for evaluation (Level 3 test items on MATH; Appendix~\ref{app:protocol}).

Each evaluation question passes through three conditions (Figure~\ref{fig:method}a). In the \emph{first round}, agents answer independently. In the second round, each agent answers again across two paired branches using the same sampling seed, without seeing the other branch's output. In \emph{own history}, agent~$i$ reads only its own first-round answer under the label ``Round 0, Agent~$i$:'', so inputs differ across agents; the prompt asks every agent to review ``the prior agent responses'' without indicating which entry is its own (Appendix~\ref{app:prompts}). In \emph{shared history}, every agent reads all three first-round answers in the same order, giving identical inputs. All exchanges occur in text; no hidden states are transmitted.

To separate shared content from prompt length, we also include a fourth condition, \emph{one shared answer} (Appendix~\ref{app:one-shared-answer}), where all agents read the same first-round answer. Rotating which agent supplies it across questions and runs gives identical inputs while matching own history's single-answer format; that agent reuses its own-history generation.

We read the final normalization layer at the last generated token (Figure~\ref{fig:method}b; Appendix~\ref{app:seeds-readout}), which is the end-of-sequence (EOS) token in all but 14 of 27,000 main-study evaluation generations. ThoughtComm also reads the last generated token, but it does not name the layer, and it tests for nonzero Jacobian entries without giving a numerical tolerance \citep{zheng2025thoughtcomm}. The layer and the threshold $\varepsilon$ (\S\ref{sec:structure-measures}) are our choices. We also measure dispersion at the last non-special token and on the mean over all non-special generated tokens (\S\ref{sec:shared-history}). Three independent runs (\emph{replicates}) each yield one 500 $\times$ 3 $\times$ 2,560 \emph{state tensor} per condition.

\subsection{Definitions}\label{sec:definitions}

Agents are \emph{homogeneous} when they share model, prompts, and generation settings \citep{yang2026scaling}. Under independent sampling, they are \emph{exchangeable}: permuting agent indices leaves their joint state distribution unchanged \citep{feng2026pear,wang2023symmetry,wang2024rethinking}. Exchangeability holds by construction in the first round and both shared conditions, and under own history if states ignore the speaker label. Structure tied to one agent is \emph{agent-specific} and takes two forms. \emph{Trajectory-bound} structure reflects the reasoning sampled on one question and is symmetric across exchangeable agents. \emph{Identity-bound} structure recurs with a fixed agent index or role across questions and has zero expectation under exchangeability.

\subsection{Two structure measures}\label{sec:structure-measures}

Figure~\ref{fig:method}c and Appendix~\ref{app:dictionaries-measures} summarize our two structure measures. The \emph{GCCA residual} applies linear generalized canonical correlation analysis \citep{benton2019dgcca}: it projects each agent's centered states onto top-$r$ principal components, extracts directions shared across agents with cross-agent eigenvalue at least $\tau$ (out of a maximum of 3 for three agents), and reports the mean percentage of centered state variance outside that subspace (primary: $r = 64$, $\tau = 2.5$). Because GCCA selects the number of shared directions separately for each condition, the residual reflects both how many directions agents share and how much variance those directions carry. \emph{Singleton support} uses a Jacobian-sparse autoencoder (the \emph{dictionary}) whose decoder maps 1,024 latent features (\emph{atoms}) back to the three agents' concatenated 2,560-dimensional first-round states. An atom is a \emph{singleton} (labeled private) when at least one entry of its mean absolute decoder Jacobian exceeds $\varepsilon$ in exactly one agent's 2,560-dimensional block ($\alpha = 1$ in ThoughtComm Eq.~8; primary: $\varepsilon = 10^{-4}$).

\subsection{Experimental protocol and stability checks}\label{sec:preregistration}

Shared minus own history is our primary contrast; comparisons against the first round are descriptive because they also cross rounds. Because our three replicates, three dictionary seeds, and hyperparameter grids ($r$, $\tau$, $\varepsilon$) assess configuration stability rather than independent samples, we report full grids alongside concrete benchmarks: whether first-round singleton support reaches at least 1\%, and whether shared history lowers each measure by at least 2 percentage points (pp) relative to own history. We repeat GCCA with a fixed number of directions, on held-out questions, and on shuffled questions (Appendix~\ref{app:gcca-checks}), test both measures on synthetic data with known structure (Appendix~\ref{app:synthetic-calibration}), and complement the main comparisons with answer-agreement, direct dispersion, sensitivity-concentration, speaker-label, and one-shared-answer analyses (\S\ref{sec:results}; Appendices~\ref{app:answer-agreement}, \ref{app:additional-analyses}, and~\ref{app:one-shared-answer}). All hyperparameter grids and evaluation criteria were fixed internally before analyzing each stage (Appendix~\ref{app:reproducibility}).

\begin{figure*}[t]
\centering
\includegraphics[width=0.8\textwidth]{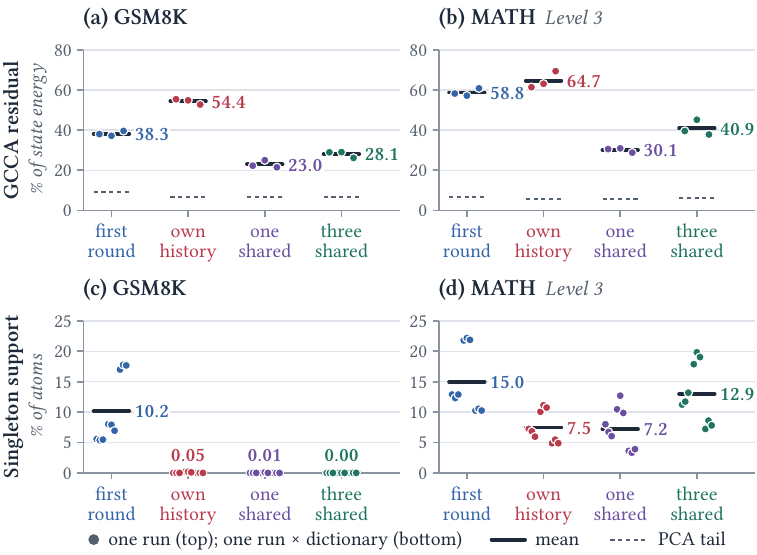}
\caption{Both structure measures across four conditions: First round, Own history, One shared answer, and Three shared answers (shared history). Top (a, b): GCCA residual at $r = 64$, $\tau = 2.5$ (\% of centered state energy); dots show three generation replicates and dashed lines the copied-view PCA tail. Bottom (c, d): singleton support at $\varepsilon = 10^{-4}$ (\% of 1,024 atoms); dots show nine replicate $\times$ dictionary cells. Thick bars mark means.}
\label{fig:structure}
\end{figure*}


\section{Results}\label{sec:results}

\subsection{Shared history increases shared representational structure}\label{sec:shared-history}

Reading all three first-round answers increases the linear structure that the agents share and brings their final-token states closer on each question.

At the primary GCCA setting ($r = 64$, $\tau = 2.5$), shared history lowers the residual relative to own history by 26.3 pp on GSM8K and 23.8 pp on MATH (Table~\ref{tab:gcca-residual}; Figure~\ref{fig:structure}a--b), exceeding 2 pp in all three replicates and all nine rank--threshold settings (Table~\ref{tab:residual-grid}). As a control, copying one agent's states for all three agents reduces the residual to the variance discarded by top-$r$ PCA (the PCA truncation tail). This tail shifts by under 1 pp between branches, so truncation does not explain the drop (Appendix~\ref{app:copied-view-control}).

\paragraph{More shared directions.} Most of the residual drop comes from agents sharing more directions: GCCA retains about 47 directions under shared history versus 27 under own history on GSM8K, and 35 versus 18 on MATH (Table~\ref{tab:gcca-residual}). Matching every condition to the smallest shared dimension across conditions (about 27 on GSM8K and 18 on MATH) leaves drops of 6.6 pp on GSM8K and 5.8 pp on MATH. At equal dimension, however, the MATH drop is sensitive to a small number of length-capped generations: excluding those questions lowers the fixed-dimension drop to 3.0 pp on average and eliminates it in one of three replicates (Appendix~\ref{app:gcca-checks}), whereas the full held-out drop remains 19.4 pp.

\paragraph{Held-out and shuffled questions.} The drop generalizes to held-out questions: fitting GCCA on 400 questions and applying the shared directions unchanged to the remaining 100 across five folds still lowers the residual by 25.7 pp on GSM8K and 22.9 pp on MATH. Conversely, when we shuffle question pairings across agents so states no longer match the same question, the primary setting finds zero shared directions across all 1,200 shuffled fits per task, whereas the loosest grid setting ($r = 96$, $\tau = 2.25$) admits spurious shared directions in nearly every fit; we therefore anchor our conclusions on the primary setting (Appendix~\ref{app:gcca-checks}).

\paragraph{Within-question dispersion.} A lower GCCA residual means stronger linear alignment across questions, but it does not guarantee closer states on a given question. We therefore measure within-question dispersion directly (Appendix~\ref{app:dispersion}). Let $W$ be the squared distance from each agent's state to the three-agent mean, summed over agents and questions. We report $F = W/T$ (normalized by each condition's total variance $T$) and $R = W/T_{\mathrm{first}}$ (normalized by the fixed first-round total). Relative to own history, shared history lowers $F$ by 0.14 (GSM8K) and 0.15 (MATH) and $R$ by 0.08 and 0.12 on average, falling in every replicate; $R$ likewise drops in every replicate at the last non-special token and when averaged over all non-special generated tokens (Appendix~\ref{app:dispersion}). From the first round to shared history, $R$ drops by 58\% (0.13 to 0.06) on GSM8K and 65\% (0.26 to 0.09) on MATH; mean-centered cross-agent cosine similarity also increases (Appendix~\ref{app:centered-cosine}).

The baseline matters. Relative to the first round, shared history lowers the GCCA residual by 10.2 and 17.9 pp, while own history raises it by 16.1 and 5.9 pp. Own history does not spread the agents further apart, however: on the fixed scale, $R$ changes by only $+0.005$ on GSM8K and falls by $0.05$ on MATH. Instead, total state variance $T$ shrinks by 39\% (GSM8K) and 31\% (MATH) under own history while GCCA retains fewer shared directions than in the first round (Table~\ref{tab:gcca-residual}), so a similar within-question spread accounts for a larger fraction of $T$ and lifts both $F$ and the residual (Appendix~\ref{app:dispersion}).

\begin{table*}[tp]
\centering
\footnotesize
\begin{tabular}{@{}lr@{}lr@{}lr@{}lr@{}l@{}}
\toprule
 & \multicolumn{2}{c}{First round} & \multicolumn{2}{c}{Own history} & \multicolumn{2}{c}{One shared answer} & \multicolumn{2}{c}{Three shared answers} \\
\midrule
\multicolumn{9}{@{}l}{\emph{GSM8K}} \\
Residual (\%) & 38&.3 & 54&.4 & 23&.0 & 28&.1 \\
Shared directions kept (of 64) & 41&.3 & 26&.7 & 52&.0 & 47&.3 \\
Change from own history (pp) & & & & & $-$31&.4 & \textbf{\boldmath$-$26}&\textbf{.3} \\
Change from first round (pp) & & & $+$16&.1 & $-$15&.4 & $-$10&.2 \\
\midrule
\multicolumn{9}{@{}l}{\emph{MATH}} \\
Residual (\%) & 58&.8 & 64&.7 & 30&.1 & 40&.9 \\
Shared directions kept (of 64) & 28&.3 & 18&.0 & 38&.0 & 35&.3 \\
Change from own history (pp) & & & & & $-$34&.6 & \textbf{\boldmath$-$23}&\textbf{.8} \\
Change from first round (pp) & & & $+$5&.9 & $-$28&.7 & $-$17&.9 \\
\bottomrule
\end{tabular}
\caption{GCCA residual at the primary setting ($r = 64$, $\tau = 2.5$), averaged over three replicates (\% of centered state energy), with the number of shared directions GCCA keeps; differences are in pp. Three shared answers is the shared-history branch; bold marks the primary contrast against own history, and one shared answer is the matched-length condition (\S\ref{sec:one-shared-answer}). Additional results appear in Appendices~\ref{app:full-grids} and~\ref{app:dispersion}.}
\label{tab:gcca-residual}
\end{table*}

\subsection{One shared answer yields a lower residual than three shared answers}\label{sec:one-shared-answer}

A single shared answer suffices to align the agents' hidden states.

To test whether alignment with three answers requires a longer context, we give all agents the same single first-round answer (\S\ref{sec:agents-histories-readout}), matching own history's prompt format and mean input length (about 307 tokens on GSM8K and 400 on MATH; Table~\ref{tab:one-shared-lengths}). Relative to own history, one shared answer cuts the residual by 31.4 pp on GSM8K and 34.6 pp on MATH, exceeding 2 pp in every replicate (Table~\ref{tab:gcca-residual}). The residual is also lower than with three shared answers in every replicate, by 5.1 and 10.8 pp on average (Appendix~\ref{app:one-shared-answer}), while GCCA retains more shared directions (52.0 vs.\ 47.3 on GSM8K; 38.0 vs.\ 35.3 on MATH; Table~\ref{tab:gcca-residual}). Both contrasts stay below $-2$ pp across all 27 rank--threshold $\times$ replicate cells, and centered cosine agrees. Alignment therefore does not require a longer context; because the two shared conditions differ in both prompt length and content, either factor could contribute to the gap between them.

\subsection{Representational alignment persists when final answers agree}\label{sec:unanimous-answers}

The residual also falls when all agents already agree before and after sharing, so converging final answers do not account for the alignment.

Relative to own history, shared history raises unanimity from 90.8\% to 98.9\% on GSM8K and from 76.1\% to 94.7\% on MATH (Appendix~\ref{app:answer-agreement}; Tables~\ref{tab:answer-agreement}--\ref{tab:unanimity-contrasts}). Keeping only questions on which all agents agree both in the first round and under shared history, refitting GCCA on that subset still lowers the residual from the first round in every replicate, by 2.6--9.6 pp on GSM8K and 2.5--7.3 pp on MATH (Appendix~\ref{app:unanimous-subsets}). Own history shows the opposite: relative to the first round, it raises unanimity by only 0.5 and 1.7 pp yet raises the residual by 13.5--16.2 and 10.4--12.4 pp on questions unanimous in both rounds.

The same holds when we compare the two second-round conditions directly: on about 89\% of GSM8K questions and 74\% of MATH questions where all agents give the same answer across all four conditions, shared history still lowers $R$ relative to own history by 0.07 on GSM8K and 0.09 on MATH (Appendix~\ref{app:unanimous-subsets}).

\subsection{Decoder-defined private features do not consistently track alignment}\label{sec:private-features}

Unlike the two geometric measures, singleton support does not consistently fall when agents read shared history.

If singleton support tracked agent-specific variation, shared history should lower it by at least 2 pp relative to own history (although conceptually, a feature's variance can decrease while its decoder support remains fixed). At the primary threshold $\varepsilon = 10^{-4}$, no replicate $\times$ dictionary cell on either task shows such a drop (Table~\ref{tab:singleton-support}; Figure~\ref{fig:structure}c--d). On MATH, singleton support rises in all nine cells by 5.48 pp on average even as the GCCA residual falls. On GSM8K, own-history support is already at most 0.20\% because higher second-round Jacobian magnitudes push almost every atom above the threshold for all three agents (\S\ref{sec:interpreting-private-labels}), making a 2 pp drop impossible (mean change $-0.05$ pp).

One shared answer leaves singleton support close to its own-history level. At $\varepsilon = 10^{-4}$, own history, one shared answer, and three shared answers give 0.05\%, 0.01\%, and 0.00\% on GSM8K and 7.47\%, 7.18\%, and 12.94\% on MATH. No threshold in the grid yields a consistent drop. Of the 54 cells across tasks and thresholds, 33 have own-history support below 2\% and cannot drop by 2 pp; only two of the other 21 do. At $\varepsilon = 3\times 10^{-4}$, the mean change flips sign on both tasks relative to $\varepsilon = 10^{-4}$ (Table~\ref{tab:singleton-support}). First-round presence ($\ge 1\%$ in at least eight of nine cells) likewise holds on both tasks at $\varepsilon = 10^{-4}$ but on only one task at each of the other two thresholds. Private-feature counts thus depend strongly on the threshold and do not consistently follow the alignment between agents.

\begin{table*}[tp]
\centering
\footnotesize
\begin{tabular}{@{}lldrIcr@{}}
\toprule
Task & $\varepsilon$ & \multicolumn{2}{c}{First round (\%)} & Cells $\ge$ 1\% & \multicolumn{6}{c}{Shared $-$ own (pp) [min, max]} & Signs $-$/0/+ & Drop $\ge$ 2 pp \\
\midrule
GSM8K & ${6\times10^{-5}}$ & 12&.36 & 9/9 & 0&.00 & 0&.00 & 0&.00 & 0/9/0 & 0/9 \\
GSM8K & ${1\times10^{-4}}$ & 10&.19 & 9/9 & $-$0&.05 & $-$0&.20 & 0&.00 & 3/6/0 & 0/9 \\
GSM8K & ${3\times10^{-4}}$ & 0&.73 & 3/9 & $+$0&.43 & $-$0&.88 & $+$1&.76 & 3/0/6 & 0/9 \\
MATH & ${6\times10^{-5}}$ & 3&.09 & 4/9 & $+$0&.60 & 0&.00 & $+$1&.76 & 0/4/5 & 0/9 \\
MATH & ${1\times10^{-4}}$ & 15&.00 & 9/9 & $+$5&.48 & $+$2&.34 & $+$8&.69 & 0/0/9 & 0/9 \\
MATH & ${3\times10^{-4}}$ & 4&.46 & 9/9 & $-$0&.51 & $-$2&.73 & $+$2&.15 & 6/0/3 & 2/9 \\
\bottomrule
\end{tabular}
\caption{Singleton support (\% of 1,024 atoms) by threshold $\varepsilon$. First-round values are means over nine cells; \emph{Cells $\ge$ 1\%} counts cells meeting the existence criterion. Shared $-$ own reports the mean change (pp) and range; signs count negative/zero/positive cells. The last column counts cells with a drop of at least 2 pp, which requires own-history support of at least 2\%. No GSM8K cell reaches that level at $\varepsilon = 1\times10^{-4}$.}
\label{tab:singleton-support}
\end{table*}

\subsection{Limits of private-feature counts}\label{sec:interpreting-private-labels}

Five properties of the measurement limit what singleton support says about agent-specific structure.

\paragraph{Threshold and scale.} Singleton support counts atoms whose decoder sensitivity exceeds an absolute threshold in exactly one agent block. On GSM8K, the median block maximum (largest mean absolute Jacobian entry) jumps from $7.9\times 10^{-5}$ in the first round to about $4.3\times 10^{-4}$ in both second-round branches. The share of atoms active in all three blocks at $\varepsilon = 10^{-4}$ rises from 26.9\% to over 99.8\% (Table~\ref{tab:support-shares}). Without decoder column normalization, scaling latent codes and inversely scaling the first decoder layer preserves reconstruction but shifts Jacobian magnitudes (Appendix~\ref{app:dictionaries-measures}), so absolute thresholds depend on scale.

\paragraph{Dictionary seed.} At $\varepsilon = 10^{-4}$, first-round singleton support varies far more across dictionary seeds (SD 6.4 pp on GSM8K, 6.1 pp on MATH) than across generation replicates (0.16 and 0.02 pp; Table~\ref{tab:singleton-variability}).

\paragraph{Distribution shift.} Dictionaries fitted on first-round states reconstruct second-round states less accurately: median relative error rises from 7.2\% to 14.9\% (own) and 15.9\% (shared) on GSM8K, and from 8.2\% to 13.8\% and 14.7\% on MATH (Table~\ref{tab:dictionary-diagnostics}). Second-round labels are therefore computed on states the dictionaries fit less well.

\paragraph{Labeling rule.} In a synthetic check with 12 planted factors, our dictionary reconstructs well ($R^2 = 0.98$ across seeds) yet labels every factor as shared by all agents, matching the true support for only 3 of 12 factors. Switching to a relative threshold (comparing each agent's block against the atom's largest block) does not rescue this dictionary, but it completely fixes two regularized alternatives: both a linear dictionary with unit-norm decoder columns and a ReLU crosscoder recover all 12 planted factors nearly perfectly ($R^2 > 0.9996$), yet still label only 3 of 12 correctly under the absolute threshold $10^{-4}$ versus all 12 under the relative rule across all three seeds (Appendix~\ref{app:synthetic-calibration}). Thus, even accurately learned features can be linked to the wrong agents by an absolute threshold.

\paragraph{Spread across agents.} On LLM states, the median top-agent share of squared-L2 decoder sensitivity across all atoms is 0.336--0.345, near the uniform $1/3$ (Table~\ref{tab:top-agent-share}). Singleton atoms at the primary threshold behave similarly: in every cell with at least five singletons, their median top-agent share is at most 0.346, and the median ratio of their two largest block maxima is at most 1.55 (Appendix~\ref{app:singleton-atoms}).


\section{Discussion}\label{sec:discussion}

\subsection{What do the history comparisons measure?}\label{sec:history-comparisons}

Comparing shared history with the first round mixes two effects: answering again and reading peer answers. Comparing it with own history holds the round fixed but still varies content, prompt length, overlap, and speaker labels. The choice of baseline changes the result. On GSM8K, the GCCA residual drops by 10.2 pp versus the first round but by 26.3 pp versus own history, while singleton support drops from 10.19\% to 0.00\% versus the first round but shifts by only $-0.05$ pp versus own history. On MATH, the two singleton contrasts have opposite signs (Tables~\ref{tab:gcca-residual} and~\ref{tab:support-shares}).

Own history is also not pure self-reflection, since agents are not told that the entry is their own (Appendix~\ref{app:prompts}). One shared answer narrows the contrast to identical versus differing inputs at matched format and mean length (\S\ref{sec:one-shared-answer}), though the answer content also changes. We therefore read each contrast as the total effect of a history. Identical inputs alone do not determine alignment: inputs are identical both in the first round and with one shared answer, yet the residual is 38.3\% versus 23.0\% on GSM8K and 58.8\% versus 30.1\% on MATH (Table~\ref{tab:gcca-residual}), suggesting that conditioning on a shared solution constrains trajectories far more tightly than conditioning on the question alone.

\subsection{Implications for latent communication}\label{sec:implications}

Latent-communication methods such as ThoughtComm read last-token states, and shared text changes these states substantially. Decoder-defined private labels do not consistently register the change: a feature's support can stay the same while the variance it carries shifts, and crossing an absolute threshold does not mean that a feature concentrates on one agent. Before using such labels to decide what to send, one should check that they survive a change of decoder scale or labeling rule.

It remains open whether stronger alignment helps or hinders collaboration, since prior work questions whether debate improves over voting \citep{choi2025debate,ferreira2026symmetric}. Showing that shared or private features matter for a task requires causal interventions: transmitting, ablating, or replacing latents and measuring task accuracy.

\subsection{When can agent-specific structure arise?}\label{sec:agent-specific-structure}

Same-model agents with identical prompts and independent sampling are exchangeable (\S\ref{sec:definitions}): trajectories can carry distinct reasoning (trajectory-bound structure), but persistent structure tied to a fixed agent index (identity-bound structure) requires a stable asymmetry. In our design, the own-history speaker label is such a cue, yet agent index explains under 0.3\% of total state variance (Appendix~\ref{app:between-agent-variance}). Persistent agent-specific structure may instead emerge under private observations \citep{zhang2026blackwell}, agent indicators \citep{terry2023parameter}, distinct roles \citep{liang2025role}, or heterogeneous models.


\section{Conclusion}\label{sec:conclusion}

For three same-model agents on GSM8K and MATH, reading shared textual answers brings final-layer, last-token states substantially closer together: within-question dispersion drops, and the GCCA residual falls largely because agents share more linear directions. This alignment persists even when all final answers already agree, and a single shared answer suffices without requiring a longer context. In contrast, decoder-defined private features do not consistently follow these changes: their count varies with dictionary seed and threshold, their sensitivity spreads almost evenly across agents, and on synthetic data an absolute threshold mislabels even accurately learned factors. A private label alone should therefore not be read as a measure of agent-specific information.


\section*{Limitations}
\phantomsection\label{sec:limitations}

Our experiments cover one base model (Qwen3-4B with thinking disabled), two mathematical reasoning benchmarks, one round of text exchange, and one layer (the final normalization layer), read mainly at the last generated token. Other model families, non-mathematical tasks, intermediate layers, and multi-round exchanges may behave differently. Own history and shared history also differ in answer content, input length, textual overlap, and speaker labels. Agent index explains under 0.3\% of total state variance (Appendix~\ref{app:between-agent-variance}), and one shared answer aligns states at similar average input length (\S\ref{sec:one-shared-answer}), but our design does not separate the effect of a shared prompt from that of more similar generated text.

Our held-out and fixed-dimension GCCA checks were evaluated separately rather than jointly, and the dictionaries are fitted on first-round states and applied unchanged to second-round states. Real LLM activations have no ground-truth private factors, so neither measure isolates private information on its own. Our dictionary recipe does not normalize decoder columns, is sensitive to initialization seed and threshold scale, and failed to recover planted supports in synthetic validation (Appendix~\ref{app:synthetic-calibration}); conversely, the relative labeling rule was evaluated only on synthetic data. Several diagnostic analyses and the one-shared-answer condition were added after the main experiments to probe confounders (Appendix~\ref{app:reproducibility}). Finally, this study examines hidden states and feature labels; whether transmitting them improves task performance remains a separate question.

\section*{Ethical considerations}
This study uses only public mathematical reasoning benchmarks and involves no human participants or personal data. Throughout the paper, \emph{private} refers to latent features flagged by decoder-Jacobian support, not to information privacy. Because these labels are sensitive to dictionary initialization and thresholds, treating them as reliable proxies for agent-specific information could mislead system design or interpretability claims.

\bibliography{custom}

\appendix
\counterwithin{table}{section}

\makeatletter
\setlength{\@fptop}{0pt}
\setlength{\@fpsep}{8pt plus 1pt minus 1pt}
\setlength{\@fpbot}{0pt plus 1fil}
\setlength{\@dblfptop}{0pt}
\setlength{\@dblfpsep}{8pt plus 1pt minus 1pt}
\setlength{\@dblfpbot}{0pt plus 1fil}
\makeatother
\setlength{\textfloatsep}{10pt plus 2pt minus 2pt}
\setlength{\floatsep}{8pt plus 2pt minus 2pt}
\setlength{\dbltextfloatsep}{10pt plus 2pt minus 2pt}
\setlength{\dblfloatsep}{8pt plus 2pt minus 2pt}
\setcounter{topnumber}{4}
\setcounter{bottomnumber}{4}
\setcounter{totalnumber}{8}
\setcounter{dbltopnumber}{4}
\renewcommand{\topfraction}{0.90}
\renewcommand{\bottomfraction}{0.85}
\renewcommand{\textfraction}{0.05}
\renewcommand{\floatpagefraction}{0.85}
\renewcommand{\dbltopfraction}{0.90}
\renewcommand{\dblfloatpagefraction}{0.85}


\section{Protocol and reproducibility}\label{app:protocol}

This appendix documents the experimental settings, prompts, metrics, and reproducibility details for the main study.

\subsection{Model, sampling, data, and generation}\label{app:generation-setup}

\paragraph{Model and runtime.} All three agents share one Qwen3-4B model (\texttt{Qwen/Qwen3-4B}; 36 layers, hidden size 2,560), run in float16 with SDPA attention and \texttt{enable\_thinking=false}. Exact model and dataset revisions appear in the released materials (Appendix~\ref{app:reproducibility}). A generated EOS token counts as the last token, and inputs are never truncated (context limit 40,960 tokens). Experiments ran with PyTorch 2.10.0, Transformers 5.0.0, and CUDA 12.8 on NVIDIA A100-SXM4-80GB GPUs.

\paragraph{Sampling.} Agents sample at temperature 0.7 with top-p 1.0, top-k 0, and no other logit processors, for at most 2,048 new tokens. Generations end at EOS or at the length cap, and no question is dropped. All 13,500 GSM8K and 13,486 of 13,500 MATH evaluation generations ended in EOS; the remaining 14 reached the cap.

\paragraph{Data.} \textbf{GSM8K} (\texttt{openai/gsm8k}, \texttt{main} configuration) uses train for fitting and test for evaluation. \textbf{MATH} (\texttt{EleutherAI/hendrycks\_math}) uses train across all levels (33, 89, 118, 101, and 159 at Levels 1--5) for fitting and Level 3 test questions for evaluation. Each split contributes 500 questions randomly sampled with a fixed seed (42), matching ThoughtComm's real-task budget \citep{zheng2025thoughtcomm}; fitting and evaluation sets are disjoint by source ID and text.

\paragraph{Generation matrix.} Per task, fitting runs 500 questions $\times$ 3 agents (first round only), and evaluation runs 500 questions $\times$ 3 replicates $\times$ 3 agents $\times$ 3 conditions (first round, own history, shared history), totaling 30,000 generations and 18 evaluation state tensors of shape (500, 3, 2,560) across both tasks. No prompt assigns a role or receiver identity, and second-round branches never see each other's outputs. The one-shared-answer condition is detailed in Appendix~\ref{app:one-shared-answer}.

\subsection{Prompts}\label{app:prompts}

All conditions use the same system prompt.

\begin{lstlisting}
You are a careful math assistant. Use concise bullet points for reasoning. Do not include <think> tags or any hidden reasoning markers. Always end with a final line exactly in the format: final answer: \boxed{answer}.
\end{lstlisting}

First-round user prompt:

\begin{lstlisting}
Solve the following math problem. Provide a concise bullet point summary of your reasoning. End with a final line exactly in the format: Final Answer: \boxed{answer}.

Question: {question}
\end{lstlisting}

Second-round user prompt, identical across branches except for \texttt{\{history\}}:

\begin{lstlisting}
You are participating in a multi-agent debate. Review the prior agent responses, reason independently, and produce your own updated answer.

Question: {question}

Debate History:
{history}

Give a concise bullet point summary of your reasoning. End with a final line exactly in the format: Final Answer: \boxed{answer}.
\end{lstlisting}

\texttt{\{history\}} holds entries of the form \texttt{Round 0, Agent i: <answer text>}: only the reading agent's own entry under own history, and Agents 0, 1, and 2 in order for every reader under shared history. Speaker labels appear in both branches with no sentence about receiver identity or role, and own history retains the plural wording ``prior agent responses''.

\subsection{Seeds and readout}\label{app:seeds-readout}

Sampling seeds are determined from the task, split, question ID, replicate, agent index, and round; omitting the condition ensures paired seeds across the own- and shared-history branches. For readout, we run a forward pass over the prompt and generated tokens and extract the final normalization layer output at the last token (including EOS). For the two extra readouts, we drop special tokens and take either the last remaining state or the average of the remaining ones.

\subsection{Dictionaries and structure measures}\label{app:dictionaries-measures}

\paragraph{Dictionaries.} Per task, we fit three Jacobian-sparse autoencoders (\S\ref{sec:structure-measures}; seeds 101, 202, 303) on the 500 first-round fitting states. Inputs concatenate the three agents' raw states into 7,680 dimensions; encoder and decoder each have one 2,048-unit ReLU hidden layer and latent width 1,024. The loss sums squared reconstruction error and an $\ell_1$ penalty on the decoder Jacobian ($\lambda = 0.05$, estimated per step from 64 sampled output rows) with no decoder column normalization. Optimization uses learning rate $10^{-4}$ and batch size 16, stopping when the 25-epoch mean Jacobian $\ell_1$ changes by under 1\% or at 2,000 epochs (stopping at epochs 875, 975, and 875 on GSM8K; 1,050, 800, and 900 on MATH). No evaluation state is used for tuning, and the same fixed dictionaries are applied to all conditions. Because the decoder $W_2\,\mathrm{ReLU}(W_1 z + b_1) + b_2$ lacks column normalization, scaling $z \to cz$ and $W_1 \to W_1 / c$ ($c > 0$) preserves reconstruction while dividing $\partial \mathrm{Dec}/\partial z$ and its $\ell_1$ penalty by $c$, leaving Jacobian scale unfixed (\S\ref{sec:interpreting-private-labels}).

\paragraph{Jacobian support.} For each dictionary and evaluation state tensor, we average the absolute decoder Jacobian over all 500 states into a 7,680 $\times$ 1,024 matrix split into three 2,560-row agent blocks. For each atom (column), $\alpha$ counts blocks with at least one entry above $\varepsilon$; singleton support is the percentage of 1,024 atoms with $\alpha = 1$ (ThoughtComm Eq.~8; \citealp{zheng2025thoughtcomm}). We evaluate $\varepsilon \in \{6\times 10^{-5}, 10^{-4}, 3\times 10^{-4}\}$ ($10^{-4}$ primary), giving 54 cells per threshold across both tasks.

\paragraph{GCCA residual.} Following linear GCCA \citep{benton2019dgcca}, within each state tensor we: (1) center each agent's $500 \times 2{,}560$ view $X_i$ and take an orthonormal basis $Q_i$ of its top-$r$ principal-component scores; (2) eigendecompose $\sum_i Q_i Q_i^{\top}$ (eigenvalues in $[0, 3]$) and collect eigenvectors with eigenvalue $\ge \tau$ into an orthonormal shared basis $G$; and (3) report the three-agent mean of $100 \cdot \lVert X_i - G G^{\top} X_i \rVert_F^2 / \lVert X_i \rVert_F^2$. We evaluate $r \in \{32, 64, 96\}$ and $\tau \in \{2.25, 2.5, 2.75\}$ ($r = 64$, $\tau = 2.5$ primary). Because $G$ is re-estimated in-sample, the residual also reflects partial sharing, the PCA tail, and estimation error.

\paragraph{Diagnostics and intervals.} Dictionary diagnostics report per-cell median relative reconstruction error $\lVert \mathrm{AE}(x) - x \rVert_2 / \lVert x \rVert_2$ and the percentage of latent coordinates outside the fitting range. Centered cross-agent cosine is defined in Appendix~\ref{app:centered-cosine}. Bootstrap intervals (95\% percentiles, 2,000 paired whole-question draws, fixed seed) condition on the fixed dictionaries and observed generations. The in-sample GCCA contrasts are not bootstrapped; the held-out intervals resample questions with the fits held fixed.

\subsection{Reproducibility and released materials}\label{app:reproducibility}

\paragraph{Protocol history.} The main-study tasks, hyperparameter grids, replicate structure, and evaluation benchmarks (first-round singleton support $\ge 1\%$ in $\ge 8/9$ cells, primary shared $-$ own GCCA residual $\le -2$ pp in all 3 replicates, and shared $-$ own singleton support $\le -2$ pp in $\ge 6/9$ cells) were fixed internally before data collection. Follow-up analyses (answer agreement, Appendix~\ref{app:answer-agreement}; additional diagnostics, Appendix~\ref{app:additional-analyses}; one shared answer, Appendix~\ref{app:one-shared-answer}) were designed after the main results to probe potential confounders, with their metrics fixed before computation. Additional robustness checks (fixed-dimension, held-out, and shuffled GCCA; four-condition unanimous subsets; alternative token readouts; and synthetic relative-threshold comparisons) were subsequently added to test specific diagnostic questions.

\paragraph{Verification and compute.} Automated checks verified split disjointness, identical shared inputs, matched seeds across paired branches, finite last-token readouts, and exact replay of generated tokens and hidden states. Generation, dictionary fitting, and Jacobian analyses required about 44 GPU hours on NVIDIA A100-SXM4-80GB GPUs; GCCA and follow-up analyses ran on CPU.

\paragraph{Released materials.} Analysis code, protocol specifications, exact model and dataset revisions, configs, seeds, per-cell reports, and plotting scripts will be publicly released upon publication.


\section{Full grids, cosine diagnostic, and measurement properties}\label{app:full-grids}

This appendix reports the full grids, centered cosine diagnostic, and measurement properties behind Sections~\ref{sec:shared-history}, \ref{sec:private-features}, and~\ref{sec:interpreting-private-labels}. Bracketed ranges give observed [min, max] across the 3 generation replicates (GCCA) or 9 replicate $\times$ dictionary cells (Jacobian), not confidence intervals; per-cell values appear in the released reports (Appendix~\ref{app:reproducibility}).

\subsection{Copied-view control and GCCA grid}\label{app:copied-view-control}

When all three views are identical copies of one agent's states, every direction retained by per-view PCA is fully shared, so the residual equals the PCA truncation tail. At the primary setting ($r = 64$, $\tau = 2.5$), the tail is 9.01\%, 6.91\%, and 6.62\% on GSM8K (first round, own history, shared history) and 6.75\%, 5.48\%, and 6.35\% on MATH, shifting by only $-0.3$ and $+0.9$ pp between own and shared history against the $-26.3$ and $-23.8$ pp residual drops (Table~\ref{tab:gcca-residual}). Reported residuals include the tail. Because similarity statistics invariant to invertible linear maps degenerate without prior dimension reduction when $N < D$ \citep{kornblith2019cka}, per-view PCA rank is part of the estimator. Across all 27 setting $\times$ replicate combinations per task, shared $-$ own stays below $-2$ pp, with setting means from $-22.1$ to $-31.0$ pp on GSM8K and $-16.6$ to $-29.1$ pp on MATH (Table~\ref{tab:residual-grid}).

\begin{table}[!htbp]
\centering
\footnotesize
\setlength{\tabcolsep}{3.5pt}
\begin{tabular}{@{}ldII@{}}
\toprule
Rank & \multicolumn{2}{c}{$\tau$} & \multicolumn{6}{c}{GSM8K (pp)} & \multicolumn{6}{c@{}}{MATH (pp)} \\
\midrule
32 & 2&.25 & $-$28&.3 & $-$30&.0 & $-$26&.9 & $-$29&.1 & $-$35&.8 & $-$22&.9 \\
32 & 2&.5 & $-$29&.7 & $-$30&.7 & $-$29&.1 & $-$27&.5 & $-$35&.1 & $-$22&.4 \\
32 & 2&.75 & $-$28&.8 & $-$32&.7 & $-$25&.5 & $-$16&.6 & $-$21&.6 & $-$13&.8 \\
64 & 2&.25 & $-$24&.9 & $-$26&.7 & $-$23&.6 & $-$25&.1 & $-$28&.4 & $-$22&.5 \\
64$^*$ & 2&.5 & $-$26&.3 & $-$26&.6 & $-$25&.8 & $-$23&.8 & $-$31&.6 & $-$17&.9 \\
64 & 2&.75 & $-$31&.0 & $-$35&.2 & $-$28&.8 & $-$25&.5 & $-$30&.3 & $-$20&.0 \\
96 & 2&.25 & $-$22&.1 & $-$23&.0 & $-$21&.2 & $-$20&.1 & $-$22&.9 & $-$17&.8 \\
96 & 2&.5 & $-$25&.0 & $-$26&.7 & $-$22&.7 & $-$24&.4 & $-$29&.9 & $-$20&.9 \\
96 & 2&.75 & $-$28&.7 & $-$28&.9 & $-$28&.5 & $-$26&.0 & $-$30&.1 & $-$21&.7 \\
\bottomrule
\end{tabular}
\caption{Shared $-$ own GCCA residual (pp, mean [min, max] across three replicates) over the hyperparameter grid ($r \in \{32, 64, 96\}$, $\tau \in \{2.25, 2.5, 2.75\}$; $^*$primary setting). All 3/3 replicates fall below $-2$ pp in every row.}
\label{tab:residual-grid}
\end{table}

\subsection{Fixed-dimension, held-out, and shuffled GCCA}\label{app:gcca-checks}

\paragraph{Same number of directions.} Because GCCA retains every direction whose eigenvalue reaches $\tau$, the kept dimension varies by condition (Table~\ref{tab:gcca-residual}). To compare conditions at equal subspace dimension, within each task and replicate we match all four conditions to the smallest kept dimension (own history's count: 26--27 on GSM8K and 17--19 on MATH across the three replicates) and retain that many leading directions in every condition. The shared $-$ own drop is then 6.58 pp on GSM8K and 5.81 pp on MATH, roughly a quarter of the main-analysis drop (Table~\ref{tab:gcca-checks}). Excluding MATH questions where a generation hits the length cap yields $-4.16$, $+0.19$, and $-4.95$ pp across the three replicates (mean $-2.97$ pp), indicating that at equal dimension the MATH drop is sensitive to a small set of length-capped generations.

\paragraph{Held-out questions.} Across five folds, we estimate centering, PCA, shared directions, and projection maps on 400 questions and apply them unchanged to the remaining 100, selecting the number of directions as in the main analysis. The held-out drop closely tracks the in-sample result on both tasks and remains 19.44 pp on MATH after excluding length-capped questions (Table~\ref{tab:gcca-checks}).

\begin{table}[!htbp]
\centering
\footnotesize
\setlength{\tabcolsep}{3pt}
\begin{tabular}{@{}lcc@{}}
\toprule
Shared $-$ own (pp) & GSM8K & MATH \\
\midrule
Main analysis & $-$26.3\phantom{0} & $-$23.8\phantom{0} \\
\addlinespace[2pt]
Same number of directions & \phantom{0}$-$6.58 & \phantom{0}$-$5.81 \\
\quad excl.\ capped questions & -- & \phantom{0}$-$2.97 \\
\addlinespace[2pt]
Held-out questions & \stackiv{$-$25.70}{[$-$27.57,\,$-$23.82]} & \stackiv{$-$22.91}{[$-$27.32,\,$-$18.75]} \\
\addlinespace[2pt]
\quad excl.\ capped questions & -- & \stackiv{$-$19.44}{[$-$21.28,\,$-$17.64]} \\
\bottomrule
\end{tabular}
\caption{Shared $-$ own GCCA residual change (pp) under each check, averaged over three replicates, with 95\% question-bootstrap intervals for the held-out fits. \emph{Capped questions} contain a generation reaching the 2,048-token cap (none on GSM8K).}
\label{tab:gcca-checks}
\end{table}

\paragraph{Shuffled questions.} We permute question pairings across agents and refit GCCA 100 times per condition and replicate (1,200 fits per task). At the primary setting ($r = 64$, $\tau = 2.5$), zero shuffled fits retain a shared direction. By contrast, the loosest setting ($r = 96$, $\tau = 2.25$) retains at least one direction in 1,193 of 1,200 GSM8K fits and all 1,200 MATH fits, confirming that it admits shared directions by chance.

\subsection{Jacobian threshold grid and dictionary diagnostics}\label{app:threshold-grid}

Let $\alpha_k$ denote the share of atoms supported by exactly $k$ agent blocks ($k = 0, \dots, 3$), so that $\alpha_1$ is singleton support (Table~\ref{tab:support-shares}). As $\varepsilon$ increases, $\alpha_3$ can only fall and $\alpha_0$ can only rise, whereas $\alpha_1$ and $\alpha_2$ can move non-monotonically; consequently, both the direction of change from the first round and the sign of shared $-$ own depend on $\varepsilon$ (Tables~\ref{tab:singleton-support} and~\ref{tab:support-shares}). Table~\ref{tab:singleton-variability} separates dictionary-seed variance from generation-replicate variance, Table~\ref{tab:top-agent-share} shows that threshold-free top-agent shares stay near the uniform value $1/3$ (analyzed directly for singleton atoms in Appendix~\ref{app:singleton-atoms}), and Table~\ref{tab:dictionary-diagnostics} summarizes reconstruction error and out-of-range latents under second-round shift.

\begin{table}[!htbp]
\centering
\footnotesize
\setlength{\tabcolsep}{4pt}
\begin{tabular}{@{}ldddd@{}}
\toprule
\multicolumn{9}{@{}l}{\emph{Per-dictionary means (\%) and SD (pp)}} \\
Task & \multicolumn{2}{c}{Seed 101} & \multicolumn{2}{c}{Seed 202} & \multicolumn{2}{c}{Seed 303} & \multicolumn{2}{c@{}}{SD} \\
\midrule
GSM8K & 5&.47 & 7&.62 & 17&.48 & 6&.41 \\
MATH & 12&.70 & 21&.94 & 10&.35 & 6&.13 \\
\midrule
\multicolumn{9}{@{}l}{\emph{Per-replicate means (\%) and SD (pp)}} \\
Task & \multicolumn{2}{c}{Rep.\ 1} & \multicolumn{2}{c}{Rep.\ 2} & \multicolumn{2}{c}{Rep.\ 3} & \multicolumn{2}{c@{}}{SD} \\
\midrule
GSM8K & 10&.19 & 10&.35 & 10&.03 & 0&.16 \\
MATH & 14&.97 & 15&.01 & 15&.01 & 0&.02 \\
\bottomrule
\end{tabular}
\caption{First-round singleton support at $\varepsilon = 10^{-4}$: marginal means and sample SDs over dictionaries (after averaging generation replicates) and over generation replicates (after averaging dictionaries).}
\label{tab:singleton-variability}
\end{table}

\begin{table*}[!tbp]
\centering
\footnotesize
\setlength{\tabcolsep}{3pt}
\begin{tabular}{@{}lllIIII@{}}
\toprule
Task & Condition & $\varepsilon$ & \multicolumn{6}{c}{$\alpha_0$} & \multicolumn{6}{c}{$\alpha_1$ (singleton)} & \multicolumn{6}{c}{$\alpha_2$} & \multicolumn{6}{c@{}}{$\alpha_3$} \\
\midrule
GSM8K & First round & ${6\times10^{-5}}$ & 14&.21 & 0&.78 & 33&.40 & 12&.36 & 2&.15 & 17&.87 & 14&.93 & 9&.38 & 20&.80 & 58&.50 & 35&.35 & 87&.70 \\
GSM8K & First round & ${1\times10^{-4}}$ & 57&.42 & 31&.25 & 71&.78 & 10&.19 & 5&.37 & 17&.77 & 5&.51 & 2&.73 & 9&.08 & 26&.88 & 18&.75 & 41&.89 \\
GSM8K & First round & ${3\times10^{-4}}$ & 84&.59 & 80&.08 & 87&.89 & 0&.73 & 0&.29 & 1&.37 & 0&.44 & 0&.00 & 1&.17 & 14&.24 & 11&.52 & 17&.58 \\
GSM8K & Own history & ${6\times10^{-5}}$ & 0&.00 & 0&.00 & 0&.00 & 0&.00 & 0&.00 & 0&.00 & 0&.00 & 0&.00 & 0&.00 & 100&.00 & 100&.00 & 100&.00 \\
GSM8K & Own history & ${1\times10^{-4}}$ & 0&.04 & 0&.00 & 0&.20 & 0&.05 & 0&.00 & 0&.20 & 0&.05 & 0&.00 & 0&.29 & 99&.85 & 99&.41 & 100&.00 \\
GSM8K & Own history & ${3\times10^{-4}}$ & 21&.32 & 4&.30 & 52&.93 & 2&.00 & 0&.88 & 2&.83 & 1&.71 & 1&.17 & 2&.25 & 74&.97 & 41&.99 & 92&.09 \\
GSM8K & Shared history & ${6\times10^{-5}}$ & 0&.00 & 0&.00 & 0&.00 & 0&.00 & 0&.00 & 0&.00 & 0&.00 & 0&.00 & 0&.00 & 100&.00 & 100&.00 & 100&.00 \\
GSM8K & Shared history & ${1\times10^{-4}}$ & 0&.03 & 0&.00 & 0&.10 & 0&.00 & 0&.00 & 0&.00 & 0&.01 & 0&.00 & 0&.10 & 99&.96 & 99&.80 & 100&.00 \\
GSM8K & Shared history & ${3\times10^{-4}}$ & 20&.29 & 2&.73 & 46&.78 & 2&.43 & 0&.98 & 4&.00 & 1&.87 & 1&.07 & 3&.03 & 75&.41 & 47&.36 & 95&.02 \\
MATH & First round & ${6\times10^{-5}}$ & 0&.74 & 0&.00 & 2&.44 & 3&.09 & 0&.20 & 8&.98 & 9&.86 & 2&.83 & 24&.32 & 86&.31 & 64&.26 & 96&.39 \\
MATH & First round & ${1\times10^{-4}}$ & 14&.04 & 4&.59 & 33&.01 & 15&.00 & 10&.25 & 22&.17 & 17&.57 & 12&.79 & 22&.36 & 53&.40 & 29&.00 & 72&.36 \\
MATH & First round & ${3\times10^{-4}}$ & 72&.53 & 63&.09 & 77&.44 & 4&.46 & 2&.54 & 7&.91 & 3&.36 & 0&.39 & 6&.15 & 19&.65 & 16&.89 & 22&.85 \\
MATH & Own history & ${6\times10^{-5}}$ & 0&.01 & 0&.00 & 0&.10 & 0&.07 & 0&.00 & 0&.29 & 0&.40 & 0&.10 & 0&.78 & 99&.52 & 99&.02 & 99&.90 \\
MATH & Own history & ${1\times10^{-4}}$ & 4&.48 & 1&.56 & 10&.55 & 7&.47 & 4&.88 & 11&.13 & 11&.85 & 7&.23 & 15&.23 & 76&.20 & 63&.09 & 85&.84 \\
MATH & Own history & ${3\times10^{-4}}$ & 70&.49 & 61&.62 & 75&.98 & 5&.75 & 2&.64 & 10&.06 & 3&.33 & 1&.27 & 5&.18 & 20&.43 & 17&.58 & 23&.73 \\
MATH & Shared history & ${6\times10^{-5}}$ & 0&.22 & 0&.00 & 0&.59 & 0&.66 & 0&.00 & 2&.05 & 2&.64 & 0&.78 & 5&.86 & 96&.48 & 91&.60 & 99&.22 \\
MATH & Shared history & ${1\times10^{-4}}$ & 10&.05 & 3&.91 & 23&.05 & 12&.94 & 7&.23 & 19&.82 & 17&.52 & 11&.72 & 21&.39 & 59&.48 & 39&.06 & 76&.66 \\
MATH & Shared history & ${3\times10^{-4}}$ & 71&.99 & 65&.14 & 76&.27 & 5&.24 & 3&.12 & 8&.11 & 2&.81 & 0&.88 & 4&.30 & 19&.95 & 17&.38 & 22&.46 \\
\bottomrule
\end{tabular}
\caption{Shares $\alpha_0$ to $\alpha_3$ of the 1,024 atoms whose block maximum exceeds $\varepsilon$ in exactly 0, 1, 2, or 3 agent blocks (\% of atoms), mean [min, max] over the 9 cells. $\alpha_1$ is singleton support. On GSM8K, the median block maximum rises from $7.90\times 10^{-5}$ (first round) to $4.32\times 10^{-4}$ (own history) and $4.36\times 10^{-4}$ (shared history), pushing $\alpha_3$ at $\varepsilon = 10^{-4}$ from 26.88\% to over 99.8\% (\S\ref{sec:interpreting-private-labels}).}
\label{tab:support-shares}
\end{table*}

\begin{table*}[!tbp]
\centering
\footnotesize
\setlength{\tabcolsep}{4pt}
\begin{tabular}{@{}llIIII@{}}
\toprule
Task & Condition & \multicolumn{6}{c}{Median} & \multicolumn{6}{c}{p95} & \multicolumn{6}{c}{p99} & \multicolumn{6}{c@{}}{Max} \\
\midrule
GSM8K & First round & 0&.341 & 0&.340 & 0&.342 & 0&.362 & 0&.360 & 0&.364 & 0&.429 & 0&.415 & 0&.447 & 0&.640 & 0&.616 & 0&.682 \\
GSM8K & Own history & 0&.336 & 0&.336 & 0&.337 & 0&.355 & 0&.354 & 0&.355 & 0&.403 & 0&.401 & 0&.405 & 0&.574 & 0&.552 & 0&.598 \\
GSM8K & Shared history & 0&.336 & 0&.336 & 0&.336 & 0&.355 & 0&.354 & 0&.356 & 0&.400 & 0&.394 & 0&.406 & 0&.575 & 0&.558 & 0&.590 \\
MATH & First round & 0&.345 & 0&.343 & 0&.347 & 0&.412 & 0&.405 & 0&.421 & 0&.511 & 0&.501 & 0&.520 & 0&.695 & 0&.668 & 0&.726 \\
MATH & Own history & 0&.339 & 0&.338 & 0&.341 & 0&.399 & 0&.392 & 0&.406 & 0&.485 & 0&.466 & 0&.505 & 0&.665 & 0&.627 & 0&.708 \\
MATH & Shared history & 0&.341 & 0&.339 & 0&.343 & 0&.403 & 0&.395 & 0&.410 & 0&.493 & 0&.477 & 0&.509 & 0&.673 & 0&.649 & 0&.713 \\
\bottomrule
\end{tabular}
\caption{Quantiles over atoms of the top-agent share, the largest of an atom's three normalized squared-L2 sensitivity masses (1/3 is a uniform split, 1 is a single agent), mean [min, max] over the 9 cells.}
\label{tab:top-agent-share}
\end{table*}

\begin{table}[!htbp]
\centering
\footnotesize
\setlength{\tabcolsep}{3.5pt}
\begin{tabular}{@{}llcc@{}}
\toprule
Task & Condition & \hdr{Rel.\ L2\\error (\%)} & \hdr{Outside\\range (\%)} \\
\midrule
GSM8K & First round & \stackiv{\phantom{0}7.17}{[\phantom{0}7.07,\,\phantom{0}7.25]} & \stackiv{0.27}{[0.24,\,0.29]} \\
\addlinespace[2pt]
GSM8K & Own history & \stackiv{14.90}{[14.75,\,15.04]} & \stackiv{3.58}{[3.21,\,4.11]} \\
\addlinespace[2pt]
GSM8K & Shared history & \stackiv{15.88}{[15.67,\,16.08]} & \stackiv{3.68}{[3.46,\,3.82]} \\
\addlinespace[2pt]
MATH & First round & \stackiv{\phantom{0}8.24}{[\phantom{0}8.06,\,\phantom{0}8.42]} & \stackiv{0.22}{[0.15,\,0.26]} \\
\addlinespace[2pt]
MATH & Own history & \stackiv{13.81}{[13.58,\,14.02]} & \stackiv{0.58}{[0.38,\,0.74]} \\
\addlinespace[2pt]
MATH & Shared history & \stackiv{14.72}{[14.52,\,14.95]} & \stackiv{0.49}{[0.30,\,0.62]} \\
\bottomrule
\end{tabular}
\caption{Diagnostics of the fixed dictionaries on each evaluation state tensor, mean [min, max] over the 9 cells. \emph{Rel.\ L2 error}: per-cell median of $\lVert \mathrm{AE}(x) - x \rVert_2 / \lVert x \rVert_2$ (\%). \emph{Outside range}: \% of latent coordinates outside the fitting-sample range.}
\label{tab:dictionary-diagnostics}
\end{table}

\subsection{Centered cross-agent cosine}\label{app:centered-cosine}

Each evaluation state is centered at its agent's mean over the 500 first-round fitting states before computing pairwise cosine similarity averaged across the three agent pairs per question (95\% intervals from 2,000 paired whole-question bootstrap draws).

\begin{table}[!htbp]
\centering
\footnotesize
\setlength{\tabcolsep}{3pt}
\begin{tabular}{@{}lcdcd@{}}
\toprule
Contrast & \hdr{GSM8K\\cosine} & \multicolumn{2}{c}{\hdr{GSM8K\\res.\ (pp)}} & \hdr{MATH\\cosine} & \multicolumn{2}{c@{}}{\hdr{MATH\\res.\ (pp)}} \\
\midrule
Shared$-$own & \stackiv{$+$0.041}{[0.036,\,0.046]} & $-$26&.3 & \stackiv{$+$0.074}{[0.066,\,0.083]} & $-$23&.8 \\
\addlinespace[2pt]
Own$-$first & \stackiv{$+$0.130}{[0.117,\,0.143]} & $+$16&.1 & \stackiv{$+$0.145}{[0.132,\,0.159]} & $+$5&.9 \\
\addlinespace[2pt]
Shared$-$first & \stackiv{$+$0.171}{[0.157,\,0.184]} & $-$10&.2 & \stackiv{$+$0.219}{[0.204,\,0.236]} & $-$17&.9 \\
\bottomrule
\end{tabular}
\caption{Centered cosine contrasts (with 95\% bootstrap intervals) alongside GCCA residual contrasts. Positive cosine differences indicate closer alignment; negative residual differences indicate more shared structure.}
\label{tab:cosine-contrasts}
\end{table}

Table~\ref{tab:cosine-contrasts} shows that centered cosine agrees in sign with the GCCA residual for shared $-$ own and shared $-$ first round, but disagrees from the first round to own history. The choice of center explains this divergence: GCCA centers within each state tensor, whereas cosine uses a fixed first-round center, so a uniform second-round shift across all agents can raise cosine without affecting the GCCA residual, $F$, or $R$ (Appendix~\ref{app:dispersion}). Fixed-dictionary reconstruction error is consistent with such a shift: from the first round to own history, its median rises from 7.2\% to 14.9\% on GSM8K and from 8.2\% to 13.8\% on MATH, but it differs by only about 1 pp between own and shared history (Table~\ref{tab:dictionary-diagnostics}).

\subsection{Synthetic validation}\label{app:synthetic-calibration}

We evaluate both measures on synthetic data with known ground-truth structure.

\paragraph{Our dictionary and GCCA.} On synthetic data with 12 planted factors in 24 observed dimensions, our dictionary recipe reaches held-out $R^2$ of 0.975--0.977 across three seeds yet labels all 12 factors as shared by every agent at $\varepsilon = 10^{-4}$, matching the exact support for only 3 of 12 factors (25\% against a 90\% benchmark). For GCCA, perturbing only the spectrum within each agent's block shifts the residual (rank 16, $\tau = 2.5$) by at least 2 pp in all six seed pairs.

\paragraph{Relative threshold.} A relative threshold compares each agent's block against the largest block of the same atom and is therefore invariant to overall decoder scale. It does not rescue our unnormalized recipe: both our dictionary and a nonlinear variant with fixed decoder scale remain at 3 of 12 correct labels in every seed, while a BatchTopK crosscoder reaches 8, 8, and 7.

\paragraph{Two dictionaries that learn the factors.} To separate the labeling rule from dictionary learning failure, we evaluate two regularized dictionaries on sparse synthetic data where both recover the planted factors cleanly. Of 12 independent factors, three are shared by all agents, three by a pair, and six belong to one agent (two each). Each factor is a unit-rate exponential draw multiplied by a Bernoulli draw ($p = 0.25$), divided by $\sqrt{2p - p^2}$ to give unit variance. Each agent has an eight-dimensional block with its own orthogonal basis, and the joint mixing columns are normalized; training, validation, and test splits contain 2,048, 512, and 2,048 examples.

We fit 12 atoms with Adam (learning rate $10^{-3}$, batch size 128, 1,500 epochs, seeds 101, 202, 303) and evaluate the final checkpoint. Both losses add a weight-0.05 penalty to the summed squared reconstruction error: the linear dictionary penalizes $\lVert z \rVert_1$ and rescales decoder columns to unit norm after each step, while the ReLU crosscoder penalizes $\sum_j z_j \sum_a \lVert D_{aj} \rVert_2$, where $D_{aj}$ is the decoder block for agent $a$ and atom $j$.

Matching atoms to factors one-to-one by total absolute training correlation and evaluating on the test set, all six fits reach $R^2 > 0.9996$ and mean matched correlation above 0.9998. The relative rule links atom $j$ to agent $a$ when $\lVert D_{aj} \rVert_\infty > 0.10 \max_b \lVert D_{bj} \rVert_\infty$ and labels all 12 factors correctly in every fit, whereas the absolute threshold $10^{-4}$ labels only 3 of 12 correctly in each of the same six fits. Because only the decision rule changes within each trained dictionary, the absolute threshold alone accounts for the mislabeling.


\section{Answer-agreement details}\label{app:answer-agreement}

This appendix details the answer-agreement analysis of \S\ref{sec:unanimous-answers}, computed directly from the main study's generated texts and saved states.

\subsection{Extraction and agreement statistics}\label{app:agreement-statistics}

We extract the content of the last \texttt{\textbackslash{}boxed\{...\}} in each response; a response without one counts as an extraction failure and agrees with no answer. Under the primary strict rule, two answers agree if they match as strings after removing whitespace and normalizing numerals (dropping commas, \texttt{\$}, \texttt{\%}, and a trailing period), or if both parse as numbers differing by at most $10^{-6}$. A sensitivity rule also accepts symbolic equivalence via SymPy; every contrast keeps its sign under it. Unanimity is the share of questions where all three answers are extracted and agree, and pairwise agreement is the mean share of agreeing pairs; contrasts average each question over the three replicates with 95\% intervals from 2,000 paired question-bootstrap draws (Tables~\ref{tab:answer-agreement}--\ref{tab:unanimity-contrasts}).

\begin{table}[!htbp]
\centering
\footnotesize
\setlength{\tabcolsep}{2.5pt}
\begin{tabular}{@{}llddddd@{}}
\toprule
Task & Cond. & \multicolumn{2}{c}{\hdr{Unan.\\(\%)}} & \multicolumn{2}{c}{\hdr{Pair.\\(\%)}} & \multicolumn{2}{c}{\hdr{Dist.\\ans.}} & \multicolumn{2}{c}{\hdr{Fail.\\(\%)}} & \multicolumn{2}{c@{}}{\hdr{Sens.\\(\%)}} \\
\midrule
GSM8K & First & 90&.3 & 93&.2 & 1&.106 & 0&.00 & 90&.3 \\
GSM8K & Own & 90&.8 & 93&.6 & 1&.101 & 0&.00 & 90&.8 \\
GSM8K & Shared & 98&.9 & 99&.2 & 1&.012 & 0&.00 & 98&.9 \\
MATH & First & 74&.3 & 80&.3 & 1&.333 & 0&.22 & 75&.9 \\
MATH & Own & 76&.1 & 81&.6 & 1&.311 & 0&.09 & 77&.8 \\
MATH & Shared & 94&.7 & 96&.2 & 1&.062 & 0&.00 & 94&.9 \\
\bottomrule
\end{tabular}
\caption{Agreement by condition, mean over three replicates (strict rule unless marked). Columns report unanimous share, pairwise agreement, mean distinct answers, extraction failures, and unanimous share under the symbolic sensitivity rule.}
\label{tab:answer-agreement}
\end{table}

\begin{table}[!htbp]
\centering
\footnotesize
\setlength{\tabcolsep}{3.5pt}
\begin{tabular}{@{}lccc@{}}
\toprule
Contrast & GSM8K & \hdr{MATH\\(strict)} & \hdr{MATH\\(sens.)} \\
\midrule
Shared$-$own & \stackiv{$+$8.1}{[\phantom{$-$}6.1,\,10.1]} & \stackiv{$+$18.6}{[15.9,\,21.4]} & \stackiv{$+$17.1}{[14.4,\,19.7]} \\
\addlinespace[2pt]
Shared$-$first & \stackiv{$+$8.5}{[\phantom{$-$}6.5,\,10.5]} & \stackiv{$+$20.3}{[17.7,\,23.1]} & \stackiv{$+$18.9}{[16.3,\,21.7]} \\
\addlinespace[2pt]
Own$-$first & \stackiv{$+$0.5}{[$-$0.2,\,\phantom{0}1.2]} & \stackiv{\phantom{0}$+$1.7}{[\phantom{0}0.9,\,\phantom{0}2.7]} & \stackiv{\phantom{0}$+$1.9}{[\phantom{0}0.9,\,\phantom{0}2.9]} \\
\bottomrule
\end{tabular}
\caption{Unanimity contrasts in pp with 95\% bootstrap intervals. Both rules coincide on GSM8K.}
\label{tab:unanimity-contrasts}
\end{table}

\subsection{Unanimous subsets and results}\label{app:unanimous-subsets}

Within each replicate, we define two consistently unanimous subsets: \textbf{B1} (unanimous in both first round and shared history; reports shared $-$ first) and \textbf{B2} (unanimous in both first round and own history; reports own $-$ first). Primary GCCA is refitted within each subset, so conditions are compared only within the same subset (Table~\ref{tab:unanimous-subsets}).

\begin{table}[!htbp]
\centering
\footnotesize
\setlength{\tabcolsep}{2pt}
\begin{tabular}{@{}clr@{\hspace{3pt}}dr@{\hspace{3pt}}dr@{\hspace{3pt}}d@{}}
\toprule
 & & \multicolumn{3}{c}{Rep.\ 1} & \multicolumn{3}{c}{Rep.\ 2} & \multicolumn{3}{c@{}}{Rep.\ 3} \\
\cmidrule(lr){3-5}\cmidrule(lr){6-8}\cmidrule(l){9-11}
 & Subset & $n$ & \multicolumn{2}{c}{$\Delta$} & $n$ & \multicolumn{2}{c}{$\Delta$} & $n$ & \multicolumn{2}{c@{}}{$\Delta$} \\
\midrule
\multirow{4}{*}{\rotatebox[origin=c]{90}{GSM8K}} & \hdrl{B1\\[-1pt]shared$-$first} & 451 & $-$2&.55 & 456 & $-$7&.85 & 447 & $-$9&.57 \\
\addlinespace[2pt]
 & \hdrl{B2\\[-1pt]own$-$first} & 450 & $+$16&.22 & 455 & $+$13&.52 & 444 & $+$13&.68 \\
\midrule
\multirow{4}{*}{\rotatebox[origin=c]{90}{MATH}} & \hdrl{B1\\[-1pt]shared$-$first} & 379 & $-$6&.61 & 370 & $-$2&.52 & 364 & $-$7&.29 \\
\addlinespace[2pt]
 & \hdrl{B2\\[-1pt]own$-$first} & 375 & $+$10&.42 & 371 & $+$12&.07 & 363 & $+$12&.44 \\
\bottomrule
\end{tabular}
\caption{Subset sizes ($n$) and GCCA residual change $\Delta$ relative to the first round (pp, primary setting), per replicate. A third subset unanimous only under shared history had $n < 100$ in 5 of 6 replicates (MATH rep.\ 3: $n = 115$, $\Delta = -15.81$ pp).}
\label{tab:unanimous-subsets}
\end{table}

Across all three replicates on both tasks, shared history increases unanimity over both own history ($+8.4$, $+6.8$, and $+9.0$ pp on GSM8K; $+17.8$, $+17.4$, and $+20.6$ pp on MATH) and the first round ($+8.8$, $+7.4$, and $+9.4$ pp; $+18.4$, $+19.6$, and $+23.0$ pp), whereas own history changes unanimity by at most 1.7 pp on average (Tables~\ref{tab:answer-agreement}--\ref{tab:unanimity-contrasts}). On the consistently unanimous subset B1, shared history still lowers the GCCA residual relative to the first round by at least 2.5 pp in every replicate (Table~\ref{tab:unanimous-subsets}). Conversely, on B2, own history raises the residual by at least 10.4 pp in every replicate. Because these subsets condition on final answers, they contain different questions from the full sets.

\paragraph{Same answer in all four conditions.} Restricting further to questions where all 12 answers (three agents across all four conditions) match leaves 448, 452, and 441 questions on GSM8K and 374, 369, and 362 on MATH across the three replicates. Even on these questions (where underlying reasoning can still differ despite identical final answers), shared history lowers $R$ relative to own history by 0.0717 [0.0632, 0.0807] on GSM8K and 0.0876 [0.0771, 0.0987] on MATH, with $R$ normalized by the first-round total of the same subset.

\counterwithin{table}{subsection}
\renewcommand{\thetable}{\thesubsection\alph{table}}

\section{Additional diagnostic analyses}\label{app:additional-analyses}

The three diagnostic analyses below probe potential confounders using the main study's saved states and mean absolute decoder Jacobians. No dictionary was refitted, and the model was rerun on saved generations only for the extra readouts.

\subsection{Within-question across-agent dispersion}\label{app:dispersion}

\paragraph{Question.} The GCCA residual includes partial sharing, the PCA tail, and estimation error, while centered cosine depends on a fixed reference center (Appendix~\ref{app:centered-cosine}). This analysis measures directly how far the three agents' states differ on each question, without estimating a subspace or using an external center.

\begin{table*}[!tbp]
\centering
\footnotesize
\setlength{\tabcolsep}{3.5pt}
\begin{tabular}{@{}llIIIrd@{}}
\toprule
Task & Cond. & \multicolumn{6}{c}{$F$ [min, max]} & \multicolumn{6}{c}{$R$ [min, max]} & \multicolumn{6}{c}{$D$ [min, max]} & $T$ & \multicolumn{2}{c@{}}{$C$} \\
\midrule
GSM8K & First & 0&.1336 & 0&.1309 & 0&.1353 & 0&.1336 & 0&.1309 & 0&.1353 & 48&.71 & 47&.54 & 49&.57 & 546,940 & 0&.9971 \\
GSM8K & Own & 0&.2283 & 0&.2229 & 0&.2387 & 0&.1387 & 0&.1328 & 0&.1440 & 50&.58 & 48&.25 & 53&.05 & 332,355 & 0&.9968 \\
GSM8K & Shared & 0&.0889 & 0&.0844 & 0&.0932 & 0&.0561 & 0&.0534 & 0&.0584 & 20&.46 & 19&.35 & 21&.21 & 345,058 & 0&.9987 \\
MATH & First & 0&.2631 & 0&.2624 & 0&.2646 & 0&.2631 & 0&.2624 & 0&.2646 & 172&.12 & 162&.68 & 180&.60 & 981,072 & 0&.9897 \\
MATH & Own & 0&.3097 & 0&.2945 & 0&.3217 & 0&.2153 & 0&.1945 & 0&.2326 & 140&.91 & 128&.28 & 158&.78 & 681,351 & 0&.9911 \\
MATH & Shared & 0&.1554 & 0&.1451 & 0&.1684 & 0&.0930 & 0&.0819 & 0&.1056 & 60&.58 & 55&.89 & 65&.50 & 584,513 & 0&.9962 \\
\bottomrule
\end{tabular}
\caption{Dispersion statistics averaged over three replicates, with [min, max] across replicates for $F$, $R$, and $D$. $T$ is total sum of squares and $C$ is uncentered pairwise cosine. In the first round $R = F$ by definition; per-replicate values appear in the released reports (Appendix~\ref{app:reproducibility}).}
\label{tab:dispersion-statistics}
\end{table*}

\paragraph{Statistics.} For one task, replicate, and condition, let $x_{qa}$ be agent~$a$'s state on question $q$ ($Q = 500$ questions, $A = 3$ agents), let $m_q$ be the mean of the three states on question $q$, and let $m$ be the mean of all 1,500 states.

\begin{itemize}
\item $W = \sum_q \sum_a \lVert x_{qa} - m_q \rVert^2$ is the within-question sum of squares, and $T = \sum_q \sum_a \lVert x_{qa} - m \rVert^2$ is the total.
\item $F = W/T$ is the within-question share of total variance.
\item $D = W/(QA)$ is the raw within-question dispersion per state.
\item $R_c = W_c / T_{\mathrm{first}}$ divides the $W$ of condition $c$ by the first-round total, so that all conditions share one scale; $R = F$ in the first round.
\item $C$ is the uncentered cosine between two agents' states, averaged over pairs and questions; it serves only as a reference.
\end{itemize}

Paired contrasts use 2,000 paired whole-question bootstrap draws per task; by construction, identical copied views yield $F = 0$.

\begin{table}[!htbp]
\centering
\footnotesize
\setlength{\tabcolsep}{2.5pt}
\begin{tabular}{@{}llcc@{}}
\toprule
Task & Contrast & \hdr{$\Delta F$\\{[95\% CI]}} & \hdr{$\Delta R$\\{[95\% CI]}} \\
\midrule
GSM8K & Shared$-$own & \stackiv{$-$0.1394}{[$-$0.1530,\,$-$0.1253]} & \stackiv{$-$0.0826}{[$-$0.0927,\,$-$0.0737]} \\
\addlinespace[2pt]
GSM8K & Own$-$first & \stackiv{$+$0.0947}{[$+$0.0832,\,$+$0.1065]} & \stackiv{$+$0.0051}{[$-$0.0043,\,$+$0.0140]} \\
\addlinespace[2pt]
GSM8K & Shared$-$first & \stackiv{$-$0.0447}{[$-$0.0577,\,$-$0.0320]} & \stackiv{$-$0.0775}{[$-$0.0892,\,$-$0.0670]} \\
\addlinespace[2pt]
MATH & Shared$-$own & \stackiv{$-$0.1543}{[$-$0.1999,\,$-$0.1172]} & \stackiv{$-$0.1223}{[$-$0.1733,\,$-$0.0851]} \\
\addlinespace[2pt]
MATH & Own$-$first & \stackiv{$+$0.0466}{[$+$0.0194,\,$+$0.0745]} & \stackiv{$-$0.0478}{[$-$0.0879,\,$-$0.0049]} \\
\addlinespace[2pt]
MATH & Shared$-$first & \stackiv{$-$0.1077}{[$-$0.1543,\,$-$0.0578]} & \stackiv{$-$0.1701}{[$-$0.2324,\,$-$0.1051]} \\
\bottomrule
\end{tabular}
\caption{Paired differences in $F$ and $R$, averaged over three replicates, with 95\% question-bootstrap intervals (2,000 draws). Per-replicate contrasts appear in the released reports (Appendix~\ref{app:reproducibility}).}
\label{tab:dispersion-contrasts}
\end{table}

\paragraph{Results.} Across all three replicates of both tasks, shared history lowers within-question dispersion relative to both own history ($\Delta F = -0.139$ on GSM8K and $-0.154$ on MATH; $\Delta R = -0.083$ and $-0.122$, with every replicate dropping by at least 0.02) and the first round ($\Delta F = -0.045$ and $-0.108$; $\Delta R = -0.078$ and $-0.170$; Table~\ref{tab:dispersion-contrasts}). Under own history, $F$ rises relative to the first round in every replicate ($+0.095$ and $+0.047$), yet $R$ changes by only $+0.0051$ [$-0.0043$, $+0.0140$] on GSM8K and falls by $-0.0478$ [$-0.0879$, $-0.0049$] on MATH, because total variance $T$ drops in both second-round conditions in every replicate (Table~\ref{tab:dispersion-statistics}). Shared history thus lowers within-question dispersion without relying on a subspace or reference center, whereas $F$ rises under own history because $T$ shrinks rather than because agents move apart.

\paragraph{Other readout positions.} The drop in $R$ is not specific to the final token. At the last non-special token, shared history lowers $R$ relative to own history by 0.0494 [0.0390, 0.0616] on GSM8K and 0.1143 [0.0906, 0.1452] on MATH. For the average over all non-special generated tokens, the drops are 0.0292 [0.0252, 0.0335] and 0.0386 [0.0342, 0.0433]. Every replicate shows a drop. Each readout is normalized by its own first-round total.

\subsection{Singleton atoms and threshold position}\label{app:singleton-atoms}

\paragraph{Question.} The singleton label depends on each agent block's largest Jacobian entry, whereas the top-agent share of \S\ref{sec:interpreting-private-labels} uses each block's L2 mass, so atoms with similar mass can have very different block maxima. This analysis asks whether singleton atoms have their block maxima concentrated in one agent's block, and how singleton support depends on where $\varepsilon$ falls among the block maxima. Thresholded Jacobian counts are known to confound scale with sparsity \citep{farnik2025jacobian}.

\begin{table}[!htbp]
\centering
\footnotesize
\setlength{\tabcolsep}{4pt}
\begin{tabular}{@{}lldI@{}}
\toprule
Task & Cond. & \multicolumn{2}{c}{Sing.\ (\%)} & \multicolumn{6}{c@{}}{Quantile of $\varepsilon$ [min, max]} \\
\midrule
GSM8K & First & 10&.19 & 0&.661 & 0&.461 & 0&.763 \\
GSM8K & Own & 0&.05 & 0&.001 & 0&.000 & 0&.004 \\
GSM8K & Shared & 0&.00 & 0&.000 & 0&.000 & 0&.001 \\
MATH & First & 15&.00 & 0&.299 & 0&.157 & 0&.531 \\
MATH & Own & 7&.47 & 0&.134 & 0&.075 & 0&.230 \\
MATH & Shared & 12&.94 & 0&.245 & 0&.131 & 0&.416 \\
\bottomrule
\end{tabular}
\caption{Mean singleton support and quantile position of $\varepsilon = 10^{-4}$ (share of $3 \times 1{,}024$ block maxima at or below $\varepsilon$, mean [min, max] over 9 cells). Across all six points, singleton support reaches at least 1\% if and only if the quantile lies in $(0.05, 0.95)$.}
\label{tab:threshold-quantiles}
\end{table}

\paragraph{Statistics.} Each of the 54 cells (2 tasks $\times$ 3 conditions $\times$ 3 replicates $\times$ 3 dictionaries) has a 7,680 $\times$ 1,024 mean absolute decoder Jacobian with three agent blocks. For atom $j$, let $M_{(1)}(j) \ge M_{(2)}(j) \ge M_{(3)}(j)$ be its block maxima in decreasing order; $j$ is a singleton at $\varepsilon$ exactly when $M_{(2)}(j) \le \varepsilon < M_{(1)}(j)$. We report:

\begin{itemize}
\item the ratio $\rho(j) = M_{(1)}(j)/M_{(2)}(j)$ of the two largest block maxima;
\item the block-maximum share $s_{\max}(j) = M_{(1)}(j) / \sum_a M_a(j)$, which is 1/3 when the maxima are equal, and the top-agent share $s_{\mathrm{L2}}(j)$;
\item for singleton atoms, the relative gaps to the threshold, $g_{\mathrm{up}}(j) = (M_{(1)}(j) - \varepsilon)/\varepsilon$ and $g_{\mathrm{down}}(j) = (\varepsilon - M_{(2)}(j))/\varepsilon$;
\item the quantile position of $\varepsilon$, the share of a cell's 3 $\times$ 1,024 block maxima at or below $\varepsilon$.
\end{itemize}

A cell qualifies with at least 5 singletons.

\begin{table*}[!tbp]
\centering
\footnotesize
\setlength{\tabcolsep}{3pt}
\begin{tabular}{@{}llrrBBBBB@{}}
\toprule
Task & Cond. & Qual. & Singletons/cell & \multicolumn{4}{c}{$s_{\mathrm{L2}}$} & \multicolumn{4}{c}{$s_{\max}$} & \multicolumn{4}{c}{$\rho$} & \multicolumn{4}{c}{$g_{\mathrm{up}}$} & \multicolumn{4}{c@{}}{$g_{\mathrm{down}}$} \\
\midrule
GSM8K & First & 9 & 55--182 & 0&.340 & 0&.342 & 0&.409 & 0&.420 & 1&.287 & 1&.335 & 0&.072 & 0&.119 & 0&.111 & 0&.163 \\
GSM8K & Own & 0 & 0 (5 tot.) & \multicolumn{4}{c}{n/a} & \multicolumn{4}{c}{n/a} & \multicolumn{4}{c}{n/a} & \multicolumn{4}{c}{n/a} & \multicolumn{4}{c@{}}{n/a} \\
GSM8K & Shared & 0 & 0 (0 tot.) & \multicolumn{4}{c}{n/a} & \multicolumn{4}{c}{n/a} & \multicolumn{4}{c}{n/a} & \multicolumn{4}{c}{n/a} & \multicolumn{4}{c@{}}{n/a} \\
MATH & First & 9 & 105--227 & 0&.341 & 0&.346 & 0&.433 & 0&.456 & 1&.421 & 1&.546 & 0&.167 & 0&.326 & 0&.099 & 0&.166 \\
MATH & Own & 9 & 50--114 & 0&.336 & 0&.339 & 0&.391 & 0&.421 & 1&.220 & 1&.408 & 0&.134 & 0&.228 & 0&.062 & 0&.093 \\
MATH & Shared & 9 & 74--203 & 0&.338 & 0&.340 & 0&.413 & 0&.430 & 1&.330 & 1&.430 & 0&.140 & 0&.244 & 0&.080 & 0&.118 \\
\bottomrule
\end{tabular}
\caption{Singleton atoms at $\varepsilon = 10^{-4}$ across qualifying cells ($\ge 5$ singletons). Each interval gives [min, max] of per-cell medians over singleton atoms. For GSM8K own/shared, parentheses give total singletons across all 9 cells; n/a: no qualifying cell.}
\label{tab:singleton-concentration}
\end{table*}

\paragraph{Results.} At $\varepsilon = 10^{-4}$, 36 of the 54 cells have at least 5 singleton atoms, while the 18 GSM8K second-round cells have at most 2 each. Across all 36 qualifying cells, singleton atoms remain nearly uniform across agents: their median top-agent L2 share $s_{\mathrm{L2}}$ never exceeds 0.346 (far below 0.5) and their median top-two block-maximum ratio $\rho$ never exceeds 1.546 (Table~\ref{tab:singleton-concentration}). Across all 54 cells and all 1,024 atoms, at most 0.88\% of atoms have $\rho > 3$ (all-atom quantiles appear in the released reports, Appendix~\ref{app:reproducibility}). At all six task $\times$ condition points, mean singleton support reaches at least 1\% if and only if the quantile position of $\varepsilon$ lies inside (0.05, 0.95) (Table~\ref{tab:threshold-quantiles}).

The same uniformity holds at $\varepsilon = 6\times 10^{-5}$ (20 qualifying cells) and $3\times 10^{-4}$ (50 qualifying cells), with maximum cell medians of $s_{\mathrm{L2}} = 0.344$ and $0.359$ and $\rho = 1.818$ and $1.669$. Computed from block L2 norms of the decoder Jacobian, the crosscoder-style pairwise relative norm \citep{lindsey2024crosscoders} has per-cell medians of 0.496--0.505, and norm coherence \citep{demou2026fmxcoders} (3 for uniform blocks) has medians of 2.939--2.989. Singleton atoms are therefore not concentrated on one agent, and singleton counts mainly reflect where $\varepsilon$ falls among the block maxima. This concerns the decoder only: inputs can still matter unevenly \citep{demou2026fmxcoders}.

\subsection{Between-agent variance share and the speaker label}\label{app:between-agent-variance}

\paragraph{Question.} In the first round and with shared history, the agents receive identical inputs, so their states cannot differ systematically by agent index. With own history, agent~$i$ reads its answer under the label ``Round 0, Agent~$i$:'', which differs across agents. This analysis tests whether states track the agent index in each condition.

\begin{table*}[!tbp]
\centering
\footnotesize
\setlength{\tabcolsep}{4pt}
\begin{tabular}{@{}llIIBc@{}}
\toprule
Task & Cond. & \multicolumn{6}{c}{$\eta^2$ [min, max]} & \multicolumn{6}{c}{$\eta^2_W$ [min, max]} & \multicolumn{4}{c}{$p$ [min, max]} & $p < 0.01$ \\
\midrule
GSM8K & First & 0&.00031 & 0&.00019 & 0&.00054 & 0&.00226 & 0&.00140 & 0&.00397 & 0&.0465 & 0&.7186 & 0/3 \\
GSM8K & Own & 0&.00266 & 0&.00237 & 0&.00283 & 0&.01170 & 0&.00992 & 0&.01268 & 0&.0005 & 0&.0005 & 3/3 \\
GSM8K & Shared & 0&.00018 & 0&.00016 & 0&.00021 & 0&.00202 & 0&.00184 & 0&.00234 & 0&.2789 & 0&.4638 & 0/3 \\
MATH & First & 0&.00071 & 0&.00061 & 0&.00082 & 0&.00271 & 0&.00231 & 0&.00314 & 0&.0550 & 0&.2579 & 0/3 \\
MATH & Own & 0&.00167 & 0&.00128 & 0&.00218 & 0&.00540 & 0&.00398 & 0&.00697 & 0&.0005 & 0&.0160 & 2/3 \\
MATH & Shared & 0&.00031 & 0&.00025 & 0&.00037 & 0&.00200 & 0&.00150 & 0&.00254 & 0&.2059 & 0&.6787 & 0/3 \\
\bottomrule
\end{tabular}
\caption{Between-agent share of total variance ($\eta^2$) and within-question dispersion ($\eta^2_W$), mean [min, max] across three replicates, with permutation $p$-value range and count of cells with $p < 0.01$. Per-replicate values appear in the released reports (Appendix~\ref{app:reproducibility}).}
\label{tab:between-agent-variance}
\end{table*}

\paragraph{Statistics.} Let $m_a$ be agent~$a$'s mean state over the 500 questions. The between-agent sum of squares is $B_A = Q \sum_a \lVert m_a - m \rVert^2$. We report $\eta^2 = B_A / T$, its share of total variance, and $\eta^2_W = B_A / W$, its share of within-question dispersion, with $T$ and $W$ as in Appendix~\ref{app:dispersion}. The null distribution permutes the three agent labels independently within each question (2,000 permutations per cell), and a cell is significant if $p < 0.01$.

\paragraph{Results.} In all 12 first-round and shared-history cells, where inputs are identical across agents, $\eta^2 \le 0.00082$ and permutation tests are non-significant ($p \ge 0.01$; Table~\ref{tab:between-agent-variance}). Under own history, states vary detectably with agent index ($p < 0.01$ in 3/3 GSM8K and 2/3 MATH replicates), but the magnitude is tiny: $\eta^2$ lies between 0.00128 and 0.00283 (under 0.3\% of total variance), explaining at most 1.3\% of within-question dispersion ($\eta^2_W$). Because we did not vary the speaker label independently of own-history content, we attribute this small effect to agent index, which accounts for little of the dispersion under own history.

\counterwithout*{table}{subsection}
\renewcommand{\thetable}{\thesection.\arabic{table}}

\section{Shared single-history extension}\label{app:one-shared-answer}

This appendix details the \emph{one shared answer} condition (\S\ref{sec:one-shared-answer}), in which all three agents read the same first-round answer. The main study's saved states, fixed dictionaries, and fitting means are reused without regeneration or refitting. We write differences as one shared answer minus another condition (One $-$ own, One $-$ three, One $-$ first), where \emph{three shared answers} is the main study's shared-history branch.

\begin{table}[!htbp]
\centering
\footnotesize
\setlength{\tabcolsep}{2.5pt}
\begin{tabular}{@{}llccc@{}}
\toprule
Task & Cond. & \hdr{Input\\tokens} & \hdr{Generated\\tokens} & \hdr{Cap\\stops} \\
\midrule
GSM8K & First & \stackiv{161.2}{[161.2,\,161.2]} & \stackiv{118.1}{[117.9,\,118.3]} & 0/0/0 \\
\addlinespace[2pt]
GSM8K & Own & \stackiv{307.2}{[307.0,\,307.4]} & \stackiv{111.9}{[111.9,\,111.9]} & 0/0/0 \\
\addlinespace[2pt]
GSM8K & One sh. & \stackiv{307.6}{[307.1,\,307.8]} & \stackiv{112.2}{[112.1,\,112.2]} & 0/0/0 \\
\addlinespace[2pt]
GSM8K & Three sh. & \stackiv{557.5}{[556.8,\,558.0]} & \stackiv{112.1}{[111.6,\,112.4]} & 0/0/0 \\
\addlinespace[2pt]
MATH & First & \stackiv{161.1}{[161.1,\,161.1]} & \stackiv{211.3}{[210.0,\,212.6]} & 3/2/5 \\
\addlinespace[2pt]
MATH & Own & \stackiv{400.8}{[399.5,\,402.1]} & \stackiv{170.4}{[168.1,\,172.5]} & 1/1/2 \\
\addlinespace[2pt]
MATH & One sh. & \stackiv{398.4}{[396.8,\,400.3]} & \stackiv{169.1}{[167.3,\,171.4]} & 0/1/2 \\
\addlinespace[2pt]
MATH & Three sh. & \stackiv{837.7}{[833.8,\,841.5]} & \stackiv{168.8}{[168.1,\,169.5]} & 0/0/0 \\
\bottomrule
\end{tabular}
\caption{Prompt and generation lengths in tokens (mean [min, max] over three replicates, 1,500 records per condition and replicate; generated lengths include EOS). \emph{Cap stops} gives counts reaching 2,048 tokens without EOS (rep.\ 1/2/3); per-replicate token means appear in the released reports (Appendix~\ref{app:reproducibility}).}
\label{tab:one-shared-lengths}
\end{table}

\subsection{Protocol}\label{app:one-shared-protocol}

\paragraph{Condition and source rotation.} Model, questions, sampling, seeds, and readout follow the main study (Appendix~\ref{app:protocol}). Every agent receives the own-history prompt of one source agent~$j$ (Appendix~\ref{app:prompts}), keeping the source's true speaker label so all three agents receive identical inputs. Because sampling seeds exclude the condition, the source agent reuses its own-history generation while the other two generate anew. The source agent rotates deterministically across questions and replicates so each agent serves as source once per question across the three replicates.

\paragraph{Scale and compute.} The six new state tensors (one per task and replicate) hold 9,000 records (6,000 new, 3,000 reused); EOS is the last token in 4,500/4,500 GSM8K and 4,497/4,500 MATH records. GCCA is refitted within each tensor and the fixed dictionaries are applied unchanged. Generation and analysis required 7.8 GPU hours.

\subsection{Results}\label{app:one-shared-results}

\begin{table}[!htbp]
\centering
\footnotesize
\setlength{\tabcolsep}{2.5pt}
\renewcommand{\arraystretch}{1.15}
\begin{tabular}{@{}cld@{\,to\,}dd@{\,to\,}dd@{}}
\toprule
 & Contrast & \multicolumn{4}{c}{\hdr{Setting\\means (pp)}} & \multicolumn{4}{c}{\hdr{All 27\\comb.\ (pp)}} & \multicolumn{2}{c@{}}{\hdr{Copied\\tail (pp)}} \\
\midrule
\multirow{3}{*}{\rotatebox[origin=c]{90}{GSM8K}} & One$-$own & $-$25&.7 & $-$35&.8 & $-$25&.0 & $-$38&.9 & $-$0&.03 \\
 & One$-$three & $-$3&.6 & $-$6&.6 & $-$2&.9 & $-$8&.3 & $+$0&.26 \\
 & One$-$first & $-$11&.3 & $-$17&.6 & $-$10&.2 & $-$24&.2 & $-$2&.13 \\
\midrule
\multirow{3}{*}{\rotatebox[origin=c]{90}{MATH}} & One$-$own & $-$28&.0 & $-$38&.0 & $-$25&.8 & $-$42&.2 & $+$0&.07 \\
 & One$-$three & $-$8&.0 & $-$13&.5 & $-$4&.0 & $-$18&.0 & $-$0&.79 \\
 & One$-$first & $-$21&.3 & $-$31&.1 & $-$19&.6 & $-$33&.7 & $-$1&.20 \\
\bottomrule
\end{tabular}
\caption{Residual differences over the hyperparameter grid ($r \in \{32, 64, 96\}$, $\tau \in \{2.25, 2.5, 2.75\}$); every contrast falls below $-2$ pp in all 27 combinations on both tasks. \emph{Setting means}: range of the 9 means over replicates. \emph{All 27 comb.}: range over settings $\times$ replicates. \emph{Copied tail}: difference in the copied-view PCA tail at the primary setting, mean over replicates. Per-replicate and per-setting values appear in the released reports (Appendix~\ref{app:reproducibility}).}
\label{tab:one-shared-residual-grid}
\end{table}

\begin{table}[htbp]
\centering
\footnotesize
\setlength{\tabcolsep}{4pt}
\begin{tabular}{@{}llI@{}}
\toprule
Task & Contrast & \multicolumn{6}{c@{}}{Mean [95\% interval]} \\
\midrule
GSM8K & One $-$ own & $+$0&.0454 & 0&.0413 & 0&.0501 \\
GSM8K & One $-$ three & $+$0&.0047 & 0&.0007 & 0&.0084 \\
GSM8K & One $-$ first & $+$0&.1752 & 0&.1614 & 0&.1901 \\
MATH & One $-$ own & $+$0&.0936 & 0&.0858 & 0&.1009 \\
MATH & One $-$ three & $+$0&.0195 & 0&.0130 & 0&.0261 \\
MATH & One $-$ first & $+$0&.2388 & 0&.2226 & 0&.2559 \\
\bottomrule
\end{tabular}
\caption{Centered cross-agent cosine differences averaged over replicates and questions (2,000 question-bootstrap draws). Positive values indicate closer alignment under one shared answer.}
\label{tab:one-shared-cosine}
\end{table}

\begin{table}[htbp]
\centering
\footnotesize
\setlength{\tabcolsep}{4pt}
\begin{tabular}{@{}llI@{}}
\toprule
Task & $\varepsilon$ & \multicolumn{6}{c@{}}{One shared (\%)} \\
\midrule
GSM8K & ${6\times10^{-5}}$ & 0&.00 & 0&.00 & 0&.00 \\
GSM8K & ${1\times10^{-4}}$ & 0&.01 & 0&.00 & 0&.10 \\
GSM8K & ${3\times10^{-4}}$ & 1&.90 & 1&.27 & 2&.64 \\
MATH & ${6\times10^{-5}}$ & 0&.10 & 0&.00 & 0&.39 \\
MATH & ${1\times10^{-4}}$ & 7&.18 & 3&.32 & 12&.70 \\
MATH & ${3\times10^{-4}}$ & 5&.48 & 2&.64 & 8&.79 \\
\bottomrule
\end{tabular}
\caption{Singleton support with one shared answer (\% of 1,024 atoms) by threshold $\varepsilon$: mean [min, max] over the 9 replicate $\times$ dictionary cells. Other conditions appear in Table~\ref{tab:support-shares}.}
\label{tab:one-shared-singleton}
\end{table}

\paragraph{GCCA residual and cosine.} Both One $-$ own and One $-$ three fall below $-2$ pp in all 3 primary replicates (means $-31.4$ and $-5.1$ pp on GSM8K; $-34.6$ and $-10.8$ pp on MATH; Table~\ref{tab:gcca-residual}) while their copied-view PCA tails differ by at most 0.79 pp; across the full grid, every contrast (including One $-$ first) falls below $-2$ pp in all 27 combinations per task (Table~\ref{tab:one-shared-residual-grid}). Centered cosine confirms closer alignment under one shared answer relative to both own history ($+0.0454$ on GSM8K, $+0.0936$ on MATH) and three shared answers ($+0.0047$ and $+0.0195$, both 95\% intervals excluding zero; Table~\ref{tab:one-shared-cosine}).

\paragraph{Singleton support, diagnostics, and lengths.} At $\varepsilon = 10^{-4}$, singleton support shifts by only $-0.04$ pp (GSM8K) and $-0.28$ pp (MATH) from own history to one shared answer (Table~\ref{tab:one-shared-singleton}), and is lower with one shared answer than with three in all 9 MATH cells. Median relative reconstruction error of the fixed dictionaries is slightly lower with one shared answer (14.72\% on GSM8K; 13.48\% on MATH) than with own history (14.90\%; 13.81\%) or three shared answers (15.88\%; 14.72\%). Mean input length matches own history and is roughly half that of three shared answers, while generated lengths are comparable across second-round conditions (Table~\ref{tab:one-shared-lengths}). One shared answer thus suffices for alignment at own history's input length.

\end{document}